\pdfoutput=1
\documentclass[11pt,a4paper]{article}
\usepackage[margin=0.91in,nohead]{geometry}
\usepackage[T1]{fontenc}
\usepackage[utf8]{inputenc}
\usepackage{lmodern}
\usepackage{amsmath,amssymb,mathtools,amsthm}
\usepackage{graphicx,booktabs,array,caption}
\usepackage{microtype}
\usepackage{enumitem}
\setlist{topsep=3pt,itemsep=2pt,leftmargin=1.5em}
\usepackage{natbib}
\usepackage{xcolor}
\usepackage{placeins,needspace}
\usepackage{hyperref}

\newcommand{\papertitle}{Learning Coordinate Systems in Finite-Field Neural Networks: Sample Complexity, Representation and Arithmetic Limitations}
\newcommand{\authorname}{Athanasios Angelakis}
\hypersetup{
  colorlinks=true,
  linkcolor=blue!45!black,
  citecolor=blue!45!black,
  urlcolor=blue!50!black,
  pdftitle={\papertitle},
  pdfauthor={\authorname},
  pdfsubject={Supervised direction selection, finite-sample recovery and the information retained by modular readouts},
  pdfkeywords={finite fields, neural networks, discrete optimisation, initialisation, inductive bias}
}
\newcommand{\doi}[1]{\href{https://doi.org/#1}{doi:\,\nolinkurl{#1}}}

\newtheorem{theorem}{Theorem}
\newtheorem{proposition}[theorem]{Proposition}
\newtheorem{corollary}[theorem]{Corollary}
\newcommand{\magq}[1]{\lvert\cen(#1)\rvert}
\DeclareMathOperator{\Var}{Var}
\DeclareMathOperator{\Cov}{Cov}
\DeclareMathOperator{\Corr}{Corr}
\newcommand{\F}{\mathbb F}
\newcommand{\cen}{\operatorname{ctr}_q}
\newcommand{\ind}{\mathbf{1}}
\newcommand{\acc}{\operatorname{Acc}}

\title{Learning Coordinate Systems in Finite-Field Neural Networks:\\
Sample Complexity, Representation and Arithmetic Limitations}
\author{
\authorname\\
\small BioML Lab, Research Institute CODE, UniBw, Munich, Germany\\
\small Amsterdam UMC, University of Amsterdam, Amsterdam, Netherlands\\
\small \href{mailto:athanasios.angelakis@unibw.de}{athanasios.angelakis@unibw.de}
}
\date{}

\begin{document}
\maketitle
\vspace{-9mm}

\begin{abstract}
\noindent
A classifier can recover the right projections and still misclassify inputs. We isolate the effects of projection choice, threshold fitting and modular aggregation on six synthetic tasks over prime fields. Our procedure ranks projection magnitudes by absolute correlation with the labels, fits a threshold on the same examples and embeds the classifier in a network with hidden widths $(5,5,3)$. For modular XOR and a magnitude comparison, we require the procedure to recover both directions up to sign and order and to classify every input correctly. Under uniform sampling without replacement and noiseless labels, we prove matching bounds for this procedure with its specified tie rule. The worst-case label budget at confidence $1-\delta$ is of order $\min\{q^d,d\log q+q\log(1/\delta)\}$ for primes $q\ge5$, $d\ge2$ and $0<\delta\le1/2$. For $d=2$ and $q\in\{127,251,257,509\}$, the certified lower bound on joint success at 1,024 labels exceeds 97.1\% for each fixed invertible map and task. At 128 labels, mean XOR test accuracy was 99.41\%, yet only 79 of 128 classifiers were exact on the full domain. At 1,024 labels, all 128 were exact. In separate XOR experiments with a common random dense update basis, aligning the initial weights improved mean full-domain accuracy under local search by 20.71 percentage points. At $q=5,d=8$, a wider classifier recovered all axes on 16 maps per task with 2,000 labels and attained the full-domain limits of its modular readout, 77.07\% for the $\ell_1$ ball and 72.66\% for the $\ell_2$ ball. Exhaustive screening examines $(q^d-1)/2$ candidates, so its cost grows exponentially with $d$ at fixed $q$.
\end{abstract}


\section{Introduction}

What prevents a classifier from learning a rule exactly? A learner can choose uninformative projections, miss the examples that pin down its threshold, or lose information when it combines the features. These explanations call for different remedies, even when the resulting test accuracies are similar.

Earlier work on real-world tabular data \citep{angelakis2018ecr,angelakis2018aium} motivated our choice of a compact shallow-deep neural network (sDNN). To isolate these effects, we study six synthetic tasks. The learner observes $x$, while an invertible matrix $M$ over a prime field defines the latent coordinates $z=Mx$ used to generate labels. The known map lets us check which directions a learner recovers. Where we enumerate the full domain, we can also check whether the classifier is exact.

\begin{figure}[htbp]
\centering
\includegraphics[width=.90\linewidth]{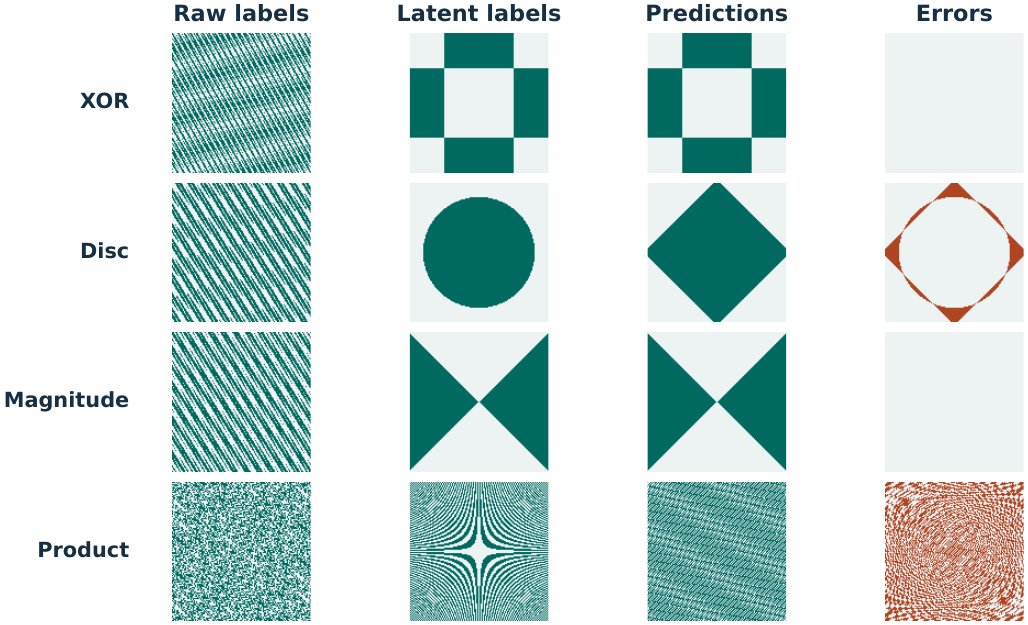}
\caption{One fixed map over $\F_{127}$, the first in the direct search experiment. Each square visualises all $127^2$ inputs. Teal indicates class one. The first column displays the labels in observed coordinates, while the other columns use latent coordinates for visualisation after fitting. Orange marks classification errors. The model received 2,000 labelled raw inputs for each task.}\label{fig:examples}
\end{figure}
\FloatBarrier

The Disc task in Figure~\ref{fig:examples} illustrates an error that more labels alone cannot fix. The classifier recovers both axes but predicts class one when the two coordinate magnitudes sum to at most 66. In centred latent coordinates this gives a diamond clipped by the grid. No linear threshold on the two magnitudes can classify the disc exactly. At $q=127$, the points $(20,50)$ and $(50,20)$ lie outside the disc, yet their midpoint $(35,35)$ lies inside. For Magnitude, the same axes suffice. For the correctly ordered difference of magnitudes, one labelled tie fixes the threshold under the smallest-maximiser rule.

Our main sDNN has hidden widths $(5,5,3)$. These primes specify layer sizes. The field characteristic $q$ determines the arithmetic independently of those widths. Even a single hidden layer of width four can represent modular XOR, so the question is how a fitting procedure selects a representation within the chosen architecture.

\paragraph{Supplying the map.}
We train the network by discrete local search. We supply $M$ through the starting weights, the update proposals, both or neither. Aligning only the start outperformed aligning only the proposals in all 64 matched comparisons on each of two fixed maps (128 in total) and in all 64 fresh blocks.

\paragraph{Learning from labels.}
When $M$ is unknown, we can construct a classifier directly from labelled examples. Two opposite rectifiers sum to the absolute value of a centred projection. We rank these magnitudes by their absolute correlations with the labels, select two linearly independent directions and fit a threshold on the same examples. Proposition~\ref{prop:embed} embeds the fitted rule in the sDNN. Theorems~\ref{th:joint} and~\ref{th:order} give label bounds for this procedure with its stated tie rule. The local search experiments address how the weights evolve under a specific optimiser.

\begingroup
\Needspace{14\baselineskip}
\small
\centerline{\textbf{Scope of the evidence}}\smallskip
\renewcommand{\arraystretch}{1.13}
\begin{tabular*}{\linewidth}{@{\extracolsep{\fill}}l@{\hspace{1em}}>{\raggedright\arraybackslash}p{.735\linewidth}@{}}
\toprule
Evidence & Question and scope \\
\midrule
Theory & How many labels suffice for the two-stage procedure to recover both directions and classify every input? What accuracy can a modular sum retain? \\
Primary (descriptive) & On the first fixed map ($M_L$), we compare initial alignment with proposal alignment using full-domain accuracy after model selection. \\
Exploratory analyses & Fresh blocks, dense updates, random search, Adam, and the wider network test how the observed effects depend on the experimental design. \\
Diagnostics & Boundary counts, prediction symmetries, and integer sums isolate the specific sources of error in the fitted classifiers. \\
\bottomrule
\end{tabular*}\par
\endgroup

\section{Related work}

\paragraph{Compact networks for tabular data.}
A useful property of many tables is that the original columns possess distinct meanings. Mixing their values can obscure the structure that a learner might otherwise exploit in the original coordinates \citep{grinsztajn2022}. Comparisons with boosted trees also depend heavily on the dataset and tuning \citep{mcelfresh2023}. For instance, residual connections and carefully chosen training defaults make multilayer perceptrons competitive on a range of tabular benchmarks \citep{gorishniy2021,realmlp2024}. Other approaches give a predictor access to neighbouring rows through retrieval \citep{tabr2024} or use a pretrained model to infer a prediction rule from labelled rows \citep{hollmann2025}. Here, we fit each model from scratch and vary a known transformation of the columns to isolate the effect of the coordinate system.

Early applications included ultrasound measurements \citep{angelakis2018acr,angelakis2018icim}. Later studies used sDNNs with fibrosis tests \citep{angelakis2025tests}, protein panels \citep{trifylli2025proteins} and extracellular vesicle measurements \citep{trifylli2025vesicles,trifylli2025hsbmb}. A five-input sDNN study \citep{angelakis2026sdnn} compared predictions with the FIB-4 index \citep{sterling2006}. These studies motivate the architecture. They provide no ground truth for which projections a network should select.

\paragraph{Coordinates and optimisation.}
Rotational invariance can carry a statistical cost when only a few original variables matter \citep{ng2004}. More generally, the symmetries of a learning algorithm constrain the functions it can learn efficiently \citep{abbe2022}. For real-valued models, the natural gradient uses a metric on parameter space to address sensitivity to reparametrisation \citep{amari1998}. Finite steps and approximations can weaken this invariance \citep{martens2020}. Diagonal AdaGrad and Adam maintain separate scales for individual coordinates \citep{duchi2011,kingma2015}. Work on rotation-equivariant updates and on the rotation sensitivity of Adam examines the consequences of that choice \citep{ling2022vectoradam,zhang2025adam}.

Our local search changes one parameter at a time. Under a dense input transformation, a change to one first-layer weight generally becomes a change to several weights. We can transport each proposed move through the transformation and replay the random choices exactly. This cleanly separates the effect of the starting point from the effect of the update rule without invoking a gradient.

\paragraph{Training with finite arithmetic.}
Discrete training includes combinatorial search over neural weights \citep{battiti1995tabu} and the direct training of Boolean circuits \citep{wilson2021boolean}. Recent work studies shallow polynomial networks over finite fields \citep{zubkov2026finite}. Our activation uses the order of centred integer representatives, and our input transformation differs from changes of field basis in extension-field multiplication \citep{zhang2026bases}. Here, a matrix mixes several coordinates over a single prime field.

\paragraph{What a network learns from arithmetic tasks.}
Studies of delayed generalisation track how networks acquire structure on arithmetic tasks \citep{power2022,liu2022}. Modular addition admits solutions based on Fourier features \citep{nanda2023grokking,gromov2023}, and different networks can implement different addition algorithms \citep{zhong2023}. Related analyses recover representations used for finite-group operations \citep{chughtai2023}. Work on learning parity studies how a network identifies relevant bits among many Boolean inputs \citep{daniely2020,barak2022}. Our XOR label combines two bits obtained by thresholding the magnitudes of hidden field coordinates. The learner sees only the mixed field elements. Theorem~\ref{th:ranking} identifies the winning projections up to sign. This precision matters because rescaling a projection leaves its span unchanged but can alter the magnitude seen by the classifier.

\paragraph{From a subspace to individual directions.}
Projection pursuit searches for informative linear combinations of variables \citep{friedman1981,huber1985}. Methods for sufficient dimension reduction use inverse conditional means \citep{li1991}, conditional covariances \citep{cook1991}, or local regression \citep{xia2002} to estimate a subspace that preserves predictive information. Recent analyses of representation learning study how gradient methods recover relevant directions in multi-index models with Gaussian inputs \citep{damian2022,bietti2025}. For our two-dimensional XOR task, the axes and diagonals span the same space. Recovering the span alone, therefore, cannot tell us whether the chosen features admit an exact threshold.

Pairing opposite rectifiers retains both signs of a response, akin to concatenated rectified linear units \citep{shang2016}. We sum the pair to obtain a magnitude and apply marginal screening \citep{guyon2003,fan2008} to these derived features. The rank test in Section~\ref{sec:learning} is the greedy algorithm for a linear matroid with a cardinality constraint \citep{edmonds1971}, maximising the sum of the selected marginal scores. Joint prediction accuracy is a separate objective, and exhaustive scoring limits the method to domains where we can visit all $(q^d-1)/2$ candidates.

\paragraph{Prediction error and exact recovery.}
Classical finite-class arguments bound the error of a predictor consistent with the training data \citep{blumer1987}. On a grid of $509^2$ points, even 99.9\% accuracy allows about 259 errors. For direction selection, we bound deviations of the moments used in ranking under sampling without replacement \citep{hoeffding1963}. Sharper concentration bounds account for the fraction of the population already sampled \citep{serfling1974,bardenet2015}. For a fixed statistic, our tie-breaking rule fails exactly when the sample misses a particular boundary (Proposition~\ref{prop:boundary}). Theorem~\ref{th:joint} adds uniform control of feature selection and counts the errors forced by each competing readout.

\paragraph{Radial targets and information loss.}
Radial functions and ball indicators have been used to separate approximation capabilities across depths \citep{eldan2016,safran2017} and to study when optimisation can exploit that extra capacity \citep{safran2022}. Our ball tasks isolate the information retained by a specified readout. The integer sum permits every decision that its residue permits. The converse can fail, an instance of the comparison of statistical experiments \citep{blackwell1953}. The Bayes decision rule under zero--one loss chooses the majority label for each observed value \citep{devroye1996}. In Section~\ref{sec:limits}, we count these majorities exactly and test whether the fitted network attains the resulting bound.

\clearpage
\section{Classification in hidden coordinates}\label{sec:setup}
Let $q$ be an odd prime, $H=(q-1)/2$, and $\cen(t)$ the unique integer in $[-H,H]$ representing $t\in\F_q$. Write $m_i$ for row $i$ of an invertible $d\times d$ matrix $M$, with $d\ge2$. For uniform $x\in\F_q^d$, the coordinates $z_i=m_i x$ are independent and uniform. Put $u_i=\magq{z_i}$, $u=u_1$, $v=u_2$. Unless explicitly stated otherwise, comparisons and sums of magnitudes below are evaluated as ordinary integers.

\begin{table}[htbp]
\centering
\caption{The six binary tasks. The first four depend only on $z_1,z_2$. We use the last two for $d\ge3$. The reference rows specify what counts as a directional match.}\label{tab:tasks}
\small
\begin{tabular*}{\linewidth}{@{\extracolsep{\fill}}lll@{}}
\toprule
Task & Condition for class one & Reference rows\\
\midrule
XOR & Exactly one of $u,v$ exceeds $q/4$ & $m_1+m_2,\ m_1-m_2$\\
Disc & $u^2+v^2\le q^2/(2\pi)$ & $m_1,m_2$\\
Magnitude & $u>v$ & $m_1,m_2$\\
Product & $\magq{z_1z_2}>q/4$ & $m_1,m_2$\\
$\ell_1$ ball & $\sum_i u_i\le c_1(q,d)$ & All $m_i$\\
$\ell_2$ ball & $\sum_i u_i^2\le c_2(q,d)$ & All $m_i$\\
\bottomrule
\end{tabular*}
\end{table}

For $p\in\{1,2\}$, choose the smallest integer $c_p$ minimising the distance between $\Pr(\sum_i u_i^p\le c_p)$ and $1/2$ under the uniform population. The generator alone uses these cuts. We compute the distribution by convolving the counts for a single coordinate $d$ times. Magnitude zero has multiplicity one, and each of $1,\ldots,H$ has multiplicity two. Ties in the magnitude comparison belong to class zero.

\paragraph{What can be identified?}
A directional match requires the selected rows to equal the reference rows up to individual signs and permutation. We do not allow arbitrary rescaling because it generally changes the magnitude response. Order matters for the magnitude decision, and the fitted readout must resolve it. A match for Product measures the recovery of particular axes, even though reciprocal rescalings also preserve the product. For XOR, adding and subtracting the two diagonal rows and dividing by two recovers $m_1,m_2$ up to signs and order. The classifier has no need to perform this conversion. In higher dimensions, learning two informative rows says nothing about the unused rows of $M$.

\subsection{Network and exact representations}\label{sec:network}
Starting from $h_0=x$, the hidden layers and output use
\[
h_\ell=\rho(W_\ell h_{\ell-1}+b_\ell),\qquad
\rho(t)=\max\{0,\cen(t)\},\qquad
\widehat y=\ind\{\cen(W_o h_L+b_o)\ge0\}.
\]
The signed score is the centred integer $s=\cen(W_o h_L+b_o)$ before the final comparison with zero. All affine maps operate over $\F_q$, with each hidden activation interpreted as its field element for the next layer. Hidden widths $(5,5,3)$ give $5d+57$ scalar slots including biases, hence 67 for two inputs. The first affine map can absorb $M$ by right multiplication.

Write $C_q(t)=\ind\{\magq{t}\ge\lceil q/4\rceil\}$ and $T_q(z)=C_q(z_1)\oplus C_q(z_2)$. The two classes of $C_q$ have sizes $H$ and $H+1$, so $T_q$ is one on $(q^2-1)/2$ of the $q^2$ latent pairs.

\begin{proposition}[Exact representations]\label{prop:rep}
Both the $(5,5,3)$ network and a single hidden layer of width four can realise $T_q(Mx)$ exactly for every odd prime $q$.
\end{proposition}
\begin{proof}
Use four first-layer units to compute $\rho(\pm z_1)$ and $\rho(\pm z_2)$. Each opposite pair sums to $u_i$. With $k=\lceil q/4\rceil$, the second layer computes $\rho(u_i-k+1)$ and $\rho(u_i-k)$ for each $i$. The arguments lie in $[-H,H]$, so the differences give $p_i=C_q(z_i)$. The third layer forms $\rho(p_1-p_2)$ and $\rho(p_2-p_1)$. Their sum minus one gives the required decision. All unused parameters are zero. Appendix~\ref{app:proof} gives the width-four construction.
\end{proof}

\subsection{What can one projection predict?}
A classifier using one affine projection may assign a separate label to every field element. The following benchmark therefore includes every nonlinear decoder of one projection.

\begin{theorem}[One affine projection]\label{th:projection}
Under the uniform distribution on $\F_q^d$, the maximum accuracy of $g(a^\top x+c)$ for predicting $T_q(Mx)$, over all $a,c$ and binary decoders $g$, is
\[
B_q=\frac{3q^2+1}{4q^2}.
\]
Both $z_1+z_2$ and $z_1-z_2$ attain the optimum with suitable decoders. The maximum is unchanged under any invertible affine reparametrisation of the inputs.
\end{theorem}

A projection partitions the domain into fibres. The best decoder labels each fibre by its majority. Appendix~\ref{app:proof} uses the inequality of \citet{pollard1974} to bound the sum of these majorities. We call a full-domain accuracy strictly above $B_q$ a \emph{crossing}. A crossing certifies that a single projection cannot account for all predictions.

For example, $C_5$ selects residues 2 and 3. The five fibres of $z_1+z_2$ in order $0,1,2,3,4$ contain $0,2,4,4,2$ positive pairs. Their majorities give $(5+3+4+4+3)/25=19/25$. Twenty correct decisions rule out a single projection. Nineteen correct decisions leave that question open.

\section{Supplying the coordinates}\label{sec:known}
We first isolate the role of the coordinate system by providing the optimiser with the map $M$. Throughout this section and Section~\ref{sec:knownresults}, $d=2$ and the label is modular XOR.

\subsection{The training rule}
Before intervention, each non-bias weight is an independent random sign. Biases start independently and uniformly in $\F_q$. For labels $y_i$ and signed scores $s_i$, we lexicographically maximise the pair
\[
\left(\sum_i\ind\{\widehat y_i=y_i\},\ \sum_i\operatorname{clip}_{[-64,64]}((2y_i-1)s_i)\right).
\]
At each of 10,000 steps, we sample a single parameter slot uniformly, then evaluate a negative increment, a positive increment, and an absolute replacement. The increment magnitude is uniform on $\{1,2,4\}$ for weights or $\{1,8,64,256\}$ for biases. The replacement is uniform in the field. The first component of the objective counts correct labels, while the clipped margin breaks ties between candidates with the same count. We consider the incumbent first, followed by the negative increment, the positive increment and the replacement. We keep the first maximiser. We score the initial state and every tenth step on the validation set using the same objective, retaining the earliest maximiser and evaluating it on the test set and the full domain.

\paragraph{Expected accuracy before training.}
For the two-input XOR experiment, fix all initial parameters other than the independent uniform output bias. At each input, adding this bias makes the output uniform on $\F_q$. The probability of predicting one is $(q+1)/(2q)$, since the nonnegative signed residues include zero. For accuracy on the uniform full domain, the class counts give
\begin{equation}\label{eq:expected}
\mathbb{E}_{b_o}\bigl[\acc\bigr]
=\frac{q^2-1}{2q^2}\frac{q+1}{2q}
+\frac{q^2+1}{2q^2}\frac{q-1}{2q}
=\frac{1}{2}-\frac{1}{2q^3}.
\end{equation}
This holds for any choice of initial input directions. The predictions at different inputs can still be strongly dependent because they share the same bias, meaning individual random starts can differ considerably in accuracy.

\subsection{Independent interventions}
Let $s$ now denote a row of two sampled input signs and $w$ the corresponding row of raw input weights. The native start sets $w=s$. The aligned start sets $w=sM$ so that $wx=sz$. Each row therefore selects, up to sign, either $z_1+z_2$ or $z_1-z_2$. Both directions attain the bound with an optimal decoder, though the learner still has to fit the biases and downstream weights.

For a proposed update to coordinate $i$ of the row $w$, use $Q=I$ for native moves and $Q=M$ for aligned moves. Write $v=wQ^{-1}$ and $e_i$ for the $i$th row of the identity. With increment $\delta$ and reset $u$, the three candidates are
\begin{equation}\label{eq:moves}
w-\delta e_iQ,\quad w+\delta e_iQ,\quad w+(u-v_i)e_iQ.
\end{equation}
The last expression replaces coordinate $v_i$ by $u$. Drawing an independent displacement in its place would change the paired trajectory. First-layer biases and all downstream weights and biases follow the original rule in every arm.

Table~\ref{tab:arms} separates the two uses of $M$. The comparison between Start and Moves asks when access to the map helps the optimiser. The comparison between Both and native training on the latent examples checks whether the implementation respects the change of coordinates.

\begin{table}[htbp]
\caption{How the four interventions use a supplied map $M$. Each row uses the same sampled sign matrix $S$ and underlying proposal draws. The update basis $Q$ determines the candidates in equation~\eqref{eq:moves}.}
\label{tab:arms}
\centering\small
\begin{tabular*}{.98\linewidth}{@{\extracolsep{\fill}}lcc l@{}}
\toprule
Intervention & Initial $W_1$ & Update basis $Q$ & Use of the map\\
\midrule
Native & $S$ & $I$ & Neither component\\
Start & $SM$ & $I$ & Initial weights only\\
Moves & $S$ & $M$ & Update proposals only\\
Both & $SM$ & $M$ & Initial weights and proposals\\
\bottomrule
\end{tabular*}
\end{table}

\subsection{When the entire trajectory is preserved}
\begin{proposition}[Matched trajectories]\label{prop:path}
For fixed latent data and identical random draws, the aligned start with aligned moves on $x=M^{-1}z$ reproduces native training on $z$ at every step. Its first weight matrix equals the latent matrix multiplied on the right by $M$. All other parameters, decisions, and selected steps agree.
\end{proposition}
\begin{proof}
At initialisation, the observed and latent first-layer weights satisfy $W_1^{(x)}=W_1^{(z)}M$. Suppose the relation holds at some step. Write the corresponding input rows as $w=vM$. Since $x=M^{-1}z$, the two rows have identical preactivations after adding their common bias. For the increment and reset candidates,
\begin{align*}
(v\pm\delta e_i)M &= w\pm\delta e_i M,\\
\bigl(v+(u-v_i)e_i\bigr)M &= w+(u-v_i)e_iM.
\end{align*}
These are precisely the observed-coordinate candidates in equation~\eqref{eq:moves}. Changes to biases and downstream parameters preserve the same relation directly. The candidates thus have identical predictions and objective values on the training and validation sets. The common tie rule selects corresponding candidates, which proves the induction step. The validation scores agree at every checkpoint, so the earliest maximisers also agree.
\end{proof}

\begin{corollary}[Freezing the input weights]\label{cor:frozen}
With $W_1=SM$ held fixed for the sampled sign matrix $S$, the accepted path of the remaining parameters is independent of $M$ for fixed latent data and shared draws, provided proposals to input weights are always vetoed.
\end{corollary}
\begin{proof}
For every allowed candidate, the first preactivation is $Sz+b_1$. Rejected changes to input weights leave the state unchanged. The same induction applies.
\end{proof}

\paragraph{Interpreting the comparison.}
Let $A_{ij}$ denote accuracy in a block, with $i,j\in\{0,1\}$ indicating aligned initialisation and aligned updates. Averaging over the other intervention gives
\begin{align*}
\Delta_{\mathrm{init}}&=\tfrac12\bigl[(A_{10}-A_{00})+(A_{11}-A_{01})\bigr],\\
\Delta_{\mathrm{move}}&=\tfrac12\bigl[(A_{01}-A_{00})+(A_{11}-A_{10})\bigr].
\end{align*}
Hence $\Delta_{\mathrm{init}}-\Delta_{\mathrm{move}}=A_{10}-A_{01}$ (Start minus Moves), even if the interventions interact. Estimating each effect separately requires the other arms as well.

\Needspace{10\baselineskip}
\section{What changes when the map is supplied?}\label{sec:knownresults}
\paragraph{Endpoints.}
We study $q\in\{251,257,3329,3331\}$. Each split in this section draws 4,000 ordered pairs without replacement, assigning 2,000 to training, 1,000 to validation, and 1,000 to testing. The primary endpoint is the selected model's exact accuracy over all $q^2$ pairs, including the observed examples. We separately report accuracy on the 1,000 disjoint test pairs. We weight fits equally. Throughout the paper, we compute paired gains from unrounded accuracies. A gain can therefore differ by 0.01 percentage points from the difference between the displayed means. We count a crossing for a fit with $n$ correct predictions over the full domain precisely when $4n>3q^2+1$.

\subsection{How sensitive is training to the choice of coordinates?}
For each prime, we crossed eight partitions, eight search seeds, and four maps (Appendix~\ref{app:design}). We held raw inputs fixed across maps, so labels varied. We started with $q=3329$ and repeated the protocol for three other primes.

As Appendix Table~\ref{tab:initial} shows, moving from identity to dense coordinates reduced mean accuracy by 21.93, 19.04, 17.82, and 18.39 percentage points in ascending prime order. The loss occurred in every matched pair. The identity yielded 47 strict crossings in 256 fits, the shear seven, the oblique map one, and the dense map zero. Since each map changed the labels attached to the fixed inputs, this comparison alone cannot isolate the contributions of initialisation and updates.

\subsection{Separating initialisation from updates on two fixed maps}
For the remaining supplied-map comparisons, we drew the latent examples $z$ first, keeping all labels identical across arms in each block. We used the two matrices
\[
M_L=\begin{pmatrix}31&47\\53&89\end{pmatrix},\qquad
M_S=\begin{pmatrix}2&3\\3&5\end{pmatrix}.
\]
Crossing four splits, four search seeds, four fields, two maps, and the four interventions in Table~\ref{tab:arms} gave 512 fits. Our primary comparison is Start minus Moves on $M_L$, with $M_S$ serving as a secondary comparison. We report both descriptively and make no claim of confirmatory inference.

Start outperformed Moves in all 64 comparisons on $M_L$ (Appendix Table~\ref{tab:pilot}). The mean difference was 22.01 points, with a descriptive 95\% interval of $[20.57,23.22]$ from resampling the crossed factors. On $M_S$, Start again won all 64 comparisons, with a mean advantage of 20.52 points, ranging from 17.72 to 22.61 across fields. Pooling these two fixed maps gives 128 wins in $2\times4\times4\times4=128$ cells and a mean gain of 21.26 points $[19.71,22.45]$. The same split and seed levels recur across cells. Table~\ref{tab:variance} reports their variation separately.

Proposition~\ref{prop:path} predicts that Both reproduces the same latent trajectory on either map. Across all 64 pairs, the recorded initial and selected full-domain counts, selected steps, and test counts agreed exactly between $M_L$ and $M_S$.

In all 22 Start fits above $B_q$ on $M_L$, the optimiser accepted no input-weight changes before selection. We therefore tested two controls. Freezing all ten input weights preserved all 22 crossings and added three. Reflecting the aligned rows by negating their second coefficient preserved coefficient magnitudes but yielded no crossings.

\subsection{Fresh maps and controlled comparisons}
We sampled 16 new invertible matrices per prime, each with a fresh sampling seed and optimisation seed. Within each of the 64 blocks, we fitted five versions of the 67-parameter model and two versions of the shallow comparator, giving 448 fits. Each pair of arms within an architecture shared the entire random schedule. The frozen control evaluated every proposed candidate and vetoed input-weight changes. We also repeated the reflection control, replacing $SM$ by $SM\operatorname{diag}(1,-1)$ at initialisation. Two reflected starts retained at least one aligned direction by chance. We kept both.

We designed this exploratory replication after inspecting the fixed-map results. The intervals in this section are descriptive, pointwise 95\% paired bootstrap intervals from 10,000 resamples of the 16 blocks within each prime. Each block comprises one draw of a map, a sample, and an optimiser seed. Full-domain enumeration eliminates uncertainty about a fitted network's accuracy, while variation across training runs remains.

\begin{table}[htbp]
\caption{Fresh maps, 64 fits per row. Initial and Test give mean held-out accuracy before training and after model selection. Full gives selected full-domain accuracy. $C$ counts fits above $B_q$. $P$ counts predictors that factor through one projection. The bottom two rows use 17 parameters. All other rows use 67.}
\label{tab:fresh}
\centering\small
\begin{tabular*}{.98\linewidth}{@{\extracolsep{\fill}}lrrrrr@{}}
\toprule
Intervention & Initial (\%) & Test (\%) & Full (\%) & $C$ & $P$\\
\midrule
Native &49.76&49.95&50.12&0&1\\
Moves &49.76&49.84&50.07&0&2\\
Reflected &49.88&50.59&50.65&0&1\\
Start &49.84&70.24&70.29&18&4\\
Frozen &49.84&72.21&72.06&20&5\\
\midrule
Native 17 &49.96&50.02&50.22&0&4\\
Start 17 &48.59&72.89&72.84&20&21\\
\bottomrule
\end{tabular*}
\end{table}

\subsection{When does the advantage appear?}
Start outperformed Moves in all 64 fresh blocks on both endpoints (Table~\ref{tab:fresh}). Mean full-domain accuracy was $70.29\%$ for Start and $50.07\%$ for Moves, a difference of 20.22 points $[18.60,21.87]$. The mean for Start remained below $75\%$, although 18 individual fits exceeded their field's bound. The differences ranged from 4.20 to 38.64 points (SD 7.20). Under a null of independent, equally likely positive and negative signs in each field, an exact two-sided paired sign test gives $2^{-63}$ for 64 wins without ties. This exploratory test concerns the direction of the difference on fresh blocks. We make no multiplicity adjustment across contrasts. It assumes independence of the joint draws, makes no equal-means claim, and excludes the crossed fixed-map cells. Table~\ref{tab:byfield} gives the results by prime. Start also exceeded Native by 20.17 points $[18.55,21.81]$.

\begin{figure}[htbp]
\centering
\includegraphics[width=\textwidth]{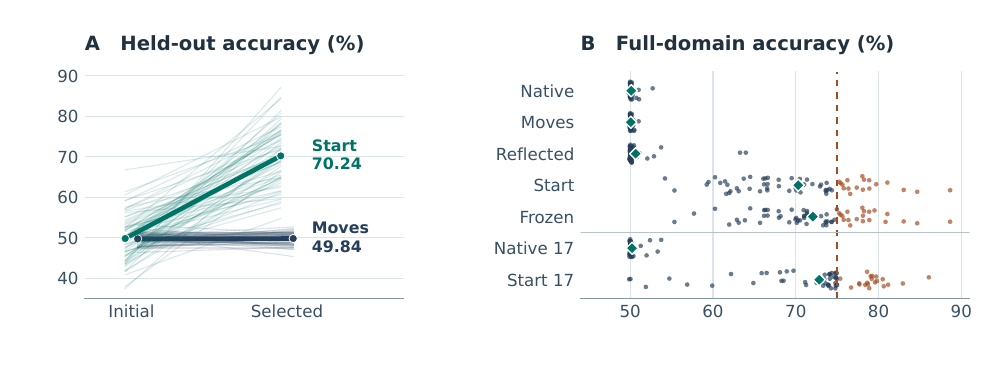}
\caption{Results for 64 fresh matched blocks. In A, fine lines connect the same fit before training and after validation selection. Thick lines show means. The horizontal offset separates the two groups. In B, dots give individual exhaustive accuracies and diamonds mark means. Orange dots exceed the exact field-specific threshold, shown rounded to 75\% by the dashed line. The final two rows use a four-unit network with 17 parameters.}
\label{fig:paired}
\end{figure}

\Needspace{5\baselineskip}
In a post hoc analysis of the saved weights (Figure~\ref{fig:paired}A), Start won 32 of 64 held-out comparisons with Moves before training. The mean gap grew from 0.08 points $[-1.38,1.56]$ to 20.40 points $[18.67,22.09]$ after selection. The paired change was 20.32 points $[18.30,22.45]$.

\subsection{Controls for direction, trainable weights and architecture}
\paragraph{Direction and magnitude.}
Start outperformed Reflected in all 64 blocks by an average of 19.64 points $[17.98,21.31]$ on the full domain. The size of an initial coefficient alone therefore cannot account for this difference. Reflection changes the direction of a row and can alter the entire hidden representation.

\paragraph{Freezing.}
Freezing the input weights preserved all 18 Start crossings and added two. Frozen exceeded Start by an average of 1.77 points $[0.84,2.78]$ over the full domain, with 15 wins, 44 ties, and five losses. In 17 of the 18 Start crossings, the optimiser accepted no input-weight change before selection. In the remaining case, it changed those weights and later restored them. An endpoint comparison alone would have missed that trajectory.

\paragraph{Architecture.}
For the 17-parameter network, Start exceeded Native in 62 of 64 comparisons, by an average of 22.61 points $[20.73,24.40]$. Comparing the two aligned models, the shallow network scored 2.54 points higher on average $[0.15,4.90]$. It won 40 of 64 comparisons and exceeded $B_q$ in 20 blocks. Changing architecture also changes how often each coefficient is visited under a fixed proposal budget. The gain from alignment therefore extends to a second architecture, but the difference between architectures cannot isolate the effect of depth. Table~\ref{tab:contrasts} summarises the paired comparisons.

\begin{table}[htbp]
\caption{Paired full-domain differences across 64 fresh blocks. Means and pointwise 95\% bootstrap intervals are in percentage points. A win means the first intervention was more accurate. Ties use exact counts. The suffix 17 denotes the shallow network.}
\label{tab:contrasts}
\centering\small
\begin{tabular*}{\linewidth}{@{\extracolsep{\fill}}lrrrrr@{}}
\toprule
Comparison & Mean & 95\% interval & Wins & Ties & Losses\\
\midrule
Start vs.\ Moves & 20.22 & $[18.60,21.87]$ & 64 & 0 & 0\\
Start vs.\ Native & 20.17 & $[18.55,21.81]$ & 64 & 0 & 0\\
Start vs.\ Reflected & 19.64 & $[17.98,21.31]$ & 64 & 0 & 0\\
Frozen vs.\ Start & 1.77 & $[0.84,2.78]$ & 15 & 44 & 5\\
\midrule
Start 17 vs.\ Native 17 & 22.61 & $[20.73,24.40]$ & 62 & 0 & 2\\
Start 17 vs.\ Start & 2.54 & $[0.15,4.90]$ & 40 & 0 & 24\\
\bottomrule
\end{tabular*}
\end{table}

\subsection{Does the density of the update basis explain the result?}
We revisited the same 64 fresh blocks in an exploratory extension. We crossed the native and aligned starts with the identity, the true map, and an independently sampled dense invertible matrix. Within each block, the two starts shared the random basis and proposal draws. All realised true maps in this panel also had four nonzero entries. With the independent basis, changing only the start increased mean full-domain accuracy from 50.07\% to 70.79\%, a paired gain of 20.71 points $[18.92,22.40]$, with 64 wins. Under the true basis, the gain was 21.16 points $[19.62,22.70]$. A difference in update density between Start and Moves therefore cannot by itself explain the effect of initialisation.

At the native start, true minus independent dense updates gave $-0.003$ points $[-0.031,0.026]$. This comparison does not establish equivalence. A random search over whole networks from the initialisation distribution averaged 50.03\% on the full domain at the same number of training evaluations and validation checks. Table~\ref{tab:bases} gives the complete comparison.

\paragraph{A real-valued comparator.}
We fitted a 67-parameter ReLU network by Adam \citep{kingma2015} on the same splits, once with observed coordinates and once with the true latent coordinates. Mean held-out accuracy increased from 50.17\% to 88.30\%, a paired gain of 38.13 points $[35.56,40.46]$ across 64 blocks. All 64 favoured the supplied inputs. This comparison measures the value of the latent inputs for a real-valued network. Ordinary backpropagation through the discrete field operations would require a relaxation or a surrogate gradient. The Adam and field experiments differ in arithmetic, objective, and computational budget, so their difference cannot isolate an optimiser effect. Appendix~\ref{app:extra} gives the training and selection rules.

\subsection{Prediction structure below the threshold}
Accuracy above $B_q$ rules out dependence on just one projection. At or below the bound, the question remains open for each fitted classifier. We can resolve it by examining the translation symmetries of its binary prediction function $f$ on $\F_q^2$.

\begin{proposition}[A structural test]\label{prop:period}
The function $f$ factors through one affine projection if and only if there is a nonzero $h\in\F_q^2$ with $f(x+h)=f(x)$ for every $x$.
\end{proposition}
\begin{proof}
Suppose $f(x)=g(a^\top x+c)$. If $a\neq0$, any nonzero vector $h$ in the kernel of $a^\top$ preserves the projection and hence the label. If $a=0$, every vector is a period. Conversely, since $q$ is prime, repeated addition of $h$ generates its entire span. Thus $f$ is constant on each coset of that span. Any nonzero linear form with this kernel indexes the cosets and provides the required projection.
\end{proof}

Two preliminary checks reduce the computation. A predictor based on a single projection labels entire parallel lines, each containing $q$ points. A positive count indivisible by $q$ therefore rules out such a representation. A first-layer weight matrix of rank at most one guarantees it. We applied the exact period check to the remaining networks (Appendix~\ref{app:design}).

Table~\ref{tab:fresh} shows why this distinction matters. Of the fresh Native models, 63 of 64 used more than one direction in their binary predictions. None exceeded $B_q$. Among the 64 aligned shallow models, 21 factored through one projection and 20 exceeded the threshold. The other 23 used more than one direction and remained below or at the threshold. Counting crossings alone would miss this group.

\FloatBarrier
\section{Learning directions from labels}\label{sec:learning}
The supplied-map experiment leaves two questions. Can a learner select the informative projections using only labelled inputs? If it can, how much of the remaining error comes from fitting the classifier that combines them?

\subsection{The supervised procedure}
An opposite pair of first-layer neurons with zero biases computes
\begin{equation}\label{eq:feature}
g_w(x)=\rho(wx)+\rho(-wx)=\magq{wx}.
\end{equation}
We identify $w$ with $-w$, selecting a single representative from each nonzero pair, for a total of $K=(q^d-1)/2$. For a training sample of size $n$, we score each pair by the absolute empirical Pearson correlation of $g_w$ with the binary labels. We assign zero to a score with a zero denominator. We visit candidates in decreasing order of score and retain a row when it increases the rank over $\F_q$. Ties follow lexicographic order among representatives whose first nonzero entry is in $\{1,\ldots,H\}$. We stop after two rows for the compact network, or $d$ for the wider variant.

For the compact network, let $g_1,g_2$ denote the selected features. We maximise the number of correct training labels over
\begin{equation}\label{eq:cut}
t=a g_1+b g_2+o,\qquad \widehat y=\ind\{t\ge\tau\},\qquad
o=\begin{cases}-aH & a=b,\\0 & a\neq b.\end{cases}
\end{equation}
We enumerate the eight nonzero pairs in $\{-1,0,1\}^2$ in lexicographic order and thresholds $\tau=-H,\ldots,H$ in ascending order, keeping the earliest maximiser. This gives the same fitting rule for XOR, Disc, Magnitude, and Product. Neither $M$ nor a task identifier enters the scoring or threshold choice. A class histogram for each signed combination evaluates every cut in $O(n+q)$ time.

\begin{proposition}[Embedding a fitted threshold]\label{prop:embed}
Every classifier in \eqref{eq:cut} is a $(5,5,3)$ network under the arithmetic of Section~\ref{sec:network}. More generally, the same last two hidden layers can threshold any centred modular affine combination of first-layer outputs.
\end{proposition}
\begin{proof}
The offset in \eqref{eq:cut} puts $t$ in $[-H,H]$. This is automatic for differences and single features. For two positive signs, it subtracts $H$ from a sum in $[0,2H]$, and for two negative signs, it adds $H$. For the general statement, take $t$ to be the centred representative of the affine combination. Choose $s=1$ if $\tau>0$ and $s=-1$ otherwise. One unit in layer two computes $r=\rho(st)$ and one in layer three copies it. The output score is $sr-\tau$. If $\tau>0$, this score belongs to $[-\tau,H-\tau]$. Otherwise, it belongs to $[-H-\tau,-\tau]$. Both intervals lie in $[-H,H]$. Its sign therefore implements $t\ge\tau$ even when $\tau=0$. Four units suffice for the two pairs in layer one. Set all unused slots to zero.
\end{proof}

This construction sets the network weights directly from the selected rows and fitted threshold, requiring no further optimisation. The following sample bounds concern this restricted procedure. Direct evaluation of all projections requires $O(ndK)$ elementary operations before ranking, with additional work for the rank tests. The search is exponential in $d$ for fixed $q$.

\Needspace{10\baselineskip}
\subsection{Why two diagonal projections solve XOR}
\begin{proposition}[Diagonal magnitudes]\label{prop:diagonal}
Let $g_+=\magq{z_1+z_2}$ and $g_-=\magq{z_1-z_2}$. With $A=\max(u,v)$ and $B=\min(u,v)$,
\[
g_++g_-=\min(2A,q-2B),\qquad
T_q(z)=\ind\{g_++g_->H\}.
\]
Thus \eqref{eq:cut} realises XOR with $(a,b,o,\tau)=(1,1,-H,1)$. For ordered axes, the choice $(1,-1,0,1)$ realises Magnitude.
\end{proposition}
\begin{proof}
Up to order, the two magnitudes are $A-B$ and $\min(A+B,q-A-B)$. The first needs no reduction since $0\le A-B\le H$. Their sum exceeds $H$ precisely when $2A>H$ and $q-2B>H$. For integer $A,B$ and odd $q$, these are $A>q/4$ and $B\le q/4$. The last assertion follows from $u>v$ if and only if $u-v\ge1$.
\end{proof}

A direction that predicts well need not maximise a particular screening criterion. In this example, we can prove the stronger statement for the correlation used in training.

\begin{theorem}[Population ranking for XOR]\label{th:ranking}
For uniform inputs and $Y=T_q(Mx)$, the only maximisers of $|\Corr(g_w(X),Y)|$ among nonzero rows, modulo sign, are $m_1+m_2$ and $m_1-m_2$. They are independent over $\F_q$.
\end{theorem}
\begin{proof}
For $t=z_1+z_2$, the positive fraction on its fibre is $2\magq{t}/q$. Indeed, the smaller bit class is a symmetric circular interval of length $H$. Its symmetric difference with its translate by $t$ has size $2\magq{t}$. The same identity holds for the difference projection. On either diagonal, the conditional mean of $Y$ is therefore linear in the magnitude feature.

For any projection $L=wX$, put $\eta_L=\mathbb E[Y\mid L]$. Then
\[
|\Corr(g_w,Y)|^2
=\frac{\Cov(g_w,\eta_L)^2}{\Var(g_w)\Var(Y)}
\le \frac{\Var(\eta_L)}{\Var(Y)}.
\]
Equality holds on the diagonals. In Appendix~\ref{app:rank}, we show that the variance of the conditional mean on the right is maximal only for scalar multiples of these two projections. If $L=\alpha t$ on such a line, equality requires $\magq{\alpha t}$ to be affine in $\magq{t}$. Both vanish at zero, have the same positive mean, and take the same set of values. Hence they must be identical. Setting $t=1$ gives $\alpha=\pm1$. Finally, the matrix taking the two axes to their sum and difference has determinant $-2\neq0$ in $\F_q$.
\end{proof}

\subsection{A second population ranking}
Magnitude compares two axes directly. Unlike the XOR diagonals, these two features have unequal absolute correlations because ties receive label zero.

\begin{theorem}[Population ranking for Magnitude]\label{th:mag}
For uniform inputs, $Y=\ind\{u>v\}$ and $q\ge5$, the two largest absolute correlations, taken modulo sign, belong to $m_2$ and $m_1$ in that order. Every other candidate scores strictly below both.
\end{theorem}
The proof in Appendix~\ref{app:mag} uses a symmetry of the label. A projection mixing the two axes and its reflection have identical correlations. The four magnitude features formed by these projections and the two axes are pairwise uncorrelated. The axes alone explain enough label variance to bound the score of each mixed projection. A separate argument excludes rescalings of the axes. At $q=3$, a mixed projection ties the weaker axis.

\subsection{Sample complexity of direction selection}
Let $U_w=g_w/H$ and $v_q=\Var(U_w)>0$, independent of the nonzero row $w$. Put $R_w=|\Cov(U_w,Y)|/\sqrt{v_q}$. Dividing all scores by the common label standard deviation gives absolute correlation. For each task, let $\Delta_q$ be the smaller reference score minus the largest score outside the two reference pairs. Theorems~\ref{th:ranking} and~\ref{th:mag} give $\Delta_q>0$ in their respective ranges. It is a function of $q$ and the task alone, computable by enumeration on the $q^2$ latent pairs. Additional coordinates introduce only zero population scores.

\begin{theorem}[A finite-sample guarantee]\label{th:sample}
Draw $1\le n\le q^d$ inputs uniformly without replacement from $\F_q^d$ and use XOR labels, or Magnitude labels for $q\ge5$. For $0<\epsilon\le v_q/6$, set
\[
L_q=3\sqrt{2/v_q}+\frac{3}{2v_q}.
\]
If $2L_q\epsilon<\Delta_q$, the probability that the two selected pairs fail to equal the reference pairs is at most
\[
2(3K+1)\exp(-2n\epsilon^2).
\]
In particular, for $0<\delta<1$, $n\ge \log(2(3K+1)/\delta)/(2\epsilon^2)$ suffices for error probability at most $\delta$ when such a sample fits in the domain.
\end{theorem}
Appendix~\ref{app:rank} takes a union bound over $3K+1$ moments for all $K=(q^d-1)/2$ candidates. Every invertible $M$ permutes the candidate sign pairs. The bound holds for each $M$ separately, with no requirement that one sample succeed for all maps. For XOR at $\delta=0.05$, the sufficient budget exceeds each of the four main two-dimensional grids, even if we replace $\Delta_q$ by the winning score $\sqrt{H(H+1)(q^2+3)/(3q^4)}$. At $q=509$ it requires at least 422,289 samples from 259,081 points. The common tolerance for every moment and candidate is conservative. Corollary~\ref{cor:joint} uses differences in population scores and variances to sharpen the bound.

\begin{proposition}[Prediction error for a consistent fit]\label{prop:consistent}
Fix a deterministic binary target on $\F_q^d$. Draw $1\le n\le q^d$ inputs uniformly without replacement. For $0<\delta<1$, with probability at least $1-\delta$ over this draw, every predictor in \eqref{eq:cut} with zero training error has full-domain error at most
\[
\frac{\log(8qK(K-1)/\delta)}{n}.
\]
\end{proposition}
\begin{proof}
There are at most $K(K-1)$ ordered pairs of distinct features and $8q$ readouts for each pair. A fixed classifier with population error $e$ avoids all its errors in a sample without replacement with probability at most $(1-e)^n\le\exp(-ne)$. A union bound over the entire class proves the claim, including when both stages use the same sample.
\end{proof}
At $q=509$, $d=2$, $n=1{,}024$ and $\delta=0.05$, this error bound rounds upwards to 3.41\%. It guarantees neither that the algorithm finds a consistent fit nor that such a fit is exact.

\subsection{How many labels determine the threshold?}
Suppose we know the correct scalar statistic. On XOR, use $t=g_++g_--H$, and on Magnitude, use $t=u-v$. In both cases, the true label is $\ind\{t\ge1\}$. The training sample can leave several thresholds tied even if the direction choice is perfect.

\Needspace{10\baselineskip}
\begin{proposition}[An exact boundary sampling law]\label{prop:boundary}
Fix either statistic before sampling. Let $N=q^d$ and let $m$ be the number of inputs with $t=0$. Then
\[
m_{\rm XOR}=2(q-1)q^{d-2},\qquad
m_{\rm Mag}=(2q-1)q^{d-2}.
\]
With $n$ samples drawn uniformly without replacement, the smallest training-error minimiser among the integer thresholds in $[-H,H]$ gives a perfect classifier with probability
\begin{equation}\label{eq:hyper}
1-\frac{\binom{N-m}{n}}{\binom{N}{n}},
\end{equation}
where the numerator is zero if $n>N-m$.
\end{proposition}
\begin{proof}
The threshold 1 fits every sample. A point with $t=0$ rules out all thresholds at most zero. If such a point is absent, threshold zero also fits, and the earliest maximiser errs somewhere on the population. For Magnitude, the equality count per latent pair is $1+4H$ by the multiplicities of absolute values. For XOR, the diagonal coordinates are independent uniform field elements. Their magnitudes sum to $H$ in $2+2+4(H-1)=4H$ ordered pairs. The remaining coordinates contribute $q^{d-2}$. Counting samples that miss this set gives \eqref{eq:hyper}.
\end{proof}
Multiplying conditional miss probabilities gives an upper bound of $\exp(-nm/N)$. For $0<\delta<1$, $\min\{N,\lceil(N/m)\log(1/\delta)\rceil\}$ labels therefore suffice for threshold error probability at most $\delta$. Equation~\eqref{eq:hyper} fixes the statistic in advance. Conditioning on a successful screen using the same labels would generally change the sampling law.

\subsection{End-to-end sample complexity}\label{sec:joint}
Even with a boundary example, a competing coefficient pair can fit every label.

Write $D_n(j)=\binom{N-j}{n}/\binom{N}{n}$ for the probability of missing a specified set of $j$ inputs, using the convention in Proposition~\ref{prop:boundary}. Let $m$ be the boundary count for the task and put
\[
r_{\rm XOR}=\frac{q^2-1}{4}q^{d-2},\qquad
r_{\rm Mag}=\frac{q^2-5}{4}q^{d-2}.
\]
Every cut using the correct features with an incorrect coefficient pair makes at least $r$ errors.

\begin{theorem}[Joint recovery and exact classification]\label{th:joint}
Fix an invertible $M$, $d\ge2$, and an odd prime $q$. Use XOR, or Magnitude with $q\ge5$. Draw $1\le n\le N=q^d$ inputs uniformly without replacement. Use the same $n$ noiseless labels for screening and fitting the readout. Let $F$ be the event that the compact two-row procedure of Section~\ref{sec:learning} misses the reference pair up to signs and order or makes any error on the full domain. Let $p_{\rm sel}$ be the probability of missing the pair. Then
\begin{equation}\label{eq:joint}
D_n(m)\ \le\ \Pr(F)\ \le\ p_{\rm sel}+D_n(m)+7qD_n(r).
\end{equation}
Take $\epsilon=\min\{v_q/6,\Delta_q/(4L_q)\}$. Then $2L_q\epsilon<\Delta_q$, so Theorem~\ref{th:sample} gives $p_{\rm sel}\le 2(3K+1)e^{-2n\epsilon^2}$ for every fixed $M$. For $0<\delta<1$, joint success has probability at least $1-\delta$ if
\begin{equation}\label{eq:budget}
n\ge\min\left\{N,\left\lceil\max\left\{
\frac{\log(6(3K+1)/\delta)}{2\epsilon^2},\
\frac{N}{m}\log\frac{3}{\delta},\
\frac{N}{r}\log\frac{21q}{\delta}
\right\}\right\rceil\right\}.
\end{equation}
\end{theorem}
\begin{proof}
Fix the reference features. Swapping the rows can reorder the cuts in \eqref{eq:cut} but preserves their set. For the correct coefficient pair, threshold one always fits. If the sample misses the boundary, threshold zero also fits and precedes one. Every earlier threshold errs on the boundary, and every incorrect coefficient pair makes at least $r$ population errors, as shown below. Thus missing the boundary precludes joint success.

Conversely, suppose the screen succeeds and the sample contains a boundary point. For the correct coefficient pair, that point rules out every threshold at most zero, so $\tau=1$ is the earliest perfect threshold. If no incorrect pair also fits, the procedure must select the correct cut. The seven incorrect pairs give at most $7q$ cuts on the fixed reference features, irrespective of the selected order. Each cut is consistent with probability at most $D_n(r)$. A union bound over these cuts, screening failure and a missed boundary proves \eqref{eq:joint} without conditioning on selection.

To see the error bound, vary one magnitude while fixing the other underlying residue. The true label is monotone in each argument, increasing in both for XOR and decreasing in the second for Magnitude. An incorrect pair omits or reverses at least one of these effects. On each corresponding fibre, its predictions are constant or oppositely monotone. Such a cut makes at least the minority count of errors because it misclassifies an entire class on that fibre. For XOR, fixing either diagonal leaves $N(1-B_q)$ minority errors in total by Theorem~\ref{th:projection}.

For Magnitude, let $f(j)=\min(2j+1,2H-2j)$ for $0\le j\le H$. Given $v=j$, this is the minority count over the $q$ choices of $z_1$. Given $u=j+1$, it is the minority count over $z_2$ for $j<H$, and $u=0$ contributes zero. The values for $j<H$ list $1,\ldots,H$ once each, with the odds ascending and the evens descending. As $f(H)=0$ and $f(0)=1$, summing over the fixed residues gives $H(H+1)-1$ and $H(H+1)$, respectively. Multiplication by $q^{d-2}$ gives the stated minimum.

Finally, apply Theorem~\ref{th:sample} and $D_n(j)\le e^{-nj/N}$, assigning $\delta/3$ to each term. At $n=N$, the ranking is the population ranking and the fit is exact.
\end{proof}

\begin{corollary}[Two-dimensional guarantee]\label{cor:joint}
For $d=2$, $q\in\{127,251,257,509\}$, and each fixed invertible $M$, the probability of joint recovery and exact classification is at least $0.95770048$ at $n=960$ and at least $0.97135904$ at $n=1{,}024$ for each of XOR and Magnitude under the sampling law of Theorem~\ref{th:joint}.
\end{corollary}
Appendix~\ref{app:cert} computes the population scores by integer summation and uses separate tolerances for the two reference rows, the eight strongest competitors and all remaining candidates. Variance-sensitive Bernstein bounds control the centred feature moments. Subtracting the screening and readout error bounds in \eqref{eq:joint} from one gives a guarantee for each fixed map and task separately. It does not apply simultaneously to all 128 maps.

\subsection{How the label requirement grows}
\begin{theorem}[Label budget for the two-row procedure]\label{th:order}
Fix either XOR or Magnitude, a prime $q\ge5$, $d\ge2$, and $0<\delta\le1/2$. Let $n_*(q,d,\delta)$ be the smallest sample size for which the compact two-row procedure of Theorem~\ref{th:joint} succeeds jointly with probability at least $1-\delta$ for every invertible $M$, under uniform sampling without replacement. Use the ordering in Section~\ref{sec:learning}, including ascending thresholds and retention of the first maximiser. For some absolute constant $C$, using natural logarithms,
\[
\frac{L}{7}\le n_*(q,d,\delta)\le C L,\qquad
L=\min\{q^d,\ d\log q+q\log(1/\delta)\}.
\]
\end{theorem}
Counting direction pairs gives the $d\log q$ lower bound for any learner that must identify the pair from binary labels under this sampling law. The $q\log(1/\delta)$ lower bound uses the specified tie rule. When the sample misses the boundary, threshold zero ties the correct threshold one and precedes it. A learner given the correct threshold need not pay this cost. Appendix~\ref{app:order} proves both bounds. For fixed $q$ and $\delta$, the label budget grows linearly in $d$ and the candidate count exponentially.

\Needspace{12\baselineskip}
\section{Local search and supervised screening without the map}\label{sec:discovery}
We ran four experiments on disjoint sets of two-dimensional maps. The 192 maps contribute 4,096 network fits. Each map has 2,000 training, 1,000 validation, and 1,000 test examples drawn without replacement. All four tasks share the map and inputs. Local search uses the validation set to select its checkpoint. The two-stage methods fit both stages on training examples alone. Each direction search uses only the raw training inputs and one column of labels. Where indicated, we permute those labels for direction selection, then fit the classifier with genuine training labels. All reported test examples remain disjoint from training and selection.

\subsection{Local search with a trainable coordinate map}
The first experiment used 16 fresh maps at each of $q=251,257,3329,3331$. We compared eight procedures on each task, giving 2,048 fits. In the tied variant, write $W_1=SB$ with a fixed $5\times2$ sign matrix $S$ and a trainable $2\times2$ matrix $B$ initialised to the identity. Whenever the original schedule selects one of the ten input weights, the tied procedure updates a uniformly drawn entry of $B$. The matrix may become singular. There are 61 free scalars in this parameterisation.

We also proposed directions using the training-label Fourier transform. At each sampled grid location, put the label minus the training mean, leaving other entries zero. Rank nonzero frequencies by the modulus of the two-dimensional discrete Fourier transform. Let $D$ contain the strongest frequency and the strongest nonparallel frequency. Write
\[
J=\begin{pmatrix}1&1\\1&-1\end{pmatrix}.
\]
In the guided variant, on alternate input steps, we replace the random reset proposal with a candidate $PD$ or $J^{-1}PD$, choosing uniformly over both forms and the eight signed permutation matrices $P$. The training objective still decides whether to accept the proposal. A separate frozen variant sets $W_1=SJ^{-1}D$ and trains only the remaining weights and biases. For comparison, two supplied-map controls freeze $SM$ or $SJ^{-1}M$. The former presents diagonal rows and the latter presents axis rows, up to sign and possible duplication.

Write $[A]=\{PA:P\text{ is a signed permutation matrix}\}$. Each row of $S$ is a row of $J$ up to sign. If $S$ has rank two, both rows occur up to sign, so $SB$ presents the two rows of $JB$. Since $J^{-1}PJ$ is again a signed permutation matrix, the required class for $B$ is $[M]$ for the XOR diagonals and $[J^{-1}M]$ for the reference axes of Disc, Magnitude and Product. If $S$ has rank one, the rows of $SB$ agree up to sign and may all vanish.

\begin{table}[htbp]
\caption{Local search and supervised initialisation. Entries are mean held-out accuracies (\%). The upper block uses 64 maps and the pilot uses 32 different maps. The bottom two rows give a separate least-squares diagnostic on the pilot features, outside the sDNN.}\label{tab:core}
\centering\small
\begin{tabular*}{\linewidth}{@{\extracolsep{\fill}}lrrrr@{}}
\toprule
Procedure & XOR & Disc & Magnitude & Product\\
\midrule
Native & 50.25 & 50.13 & 49.92 & 49.93\\
Trainable $B$ & 50.11 & 50.34 & 50.33 & 49.79\\
Guided proposals & 57.57 & 58.15 & 60.77 & 49.78\\
Guided, shuffled & 50.13 & 50.40 & 50.10 & 49.80\\
Frozen Fourier rows & 72.10 & 71.79 & 72.04 & 50.38\\
Frozen Fourier, shuffled & 50.11 & 50.21 & 49.75 & 50.03\\
Frozen $SM$ & 71.13 & 53.26 & 50.04 & 49.78\\
Frozen $SJ^{-1}M$ & 67.06 & 72.21 & 71.32 & 50.30\\
\midrule
Pilot, native &49.26&50.01&49.85&50.59\\
Pilot, fitted neuron pairs &62.81&61.58&67.25&49.53\\
Pilot, shuffled pairs &49.53&50.12&50.08&49.80\\
\midrule
Least squares, fitted pairs &99.31&90.70&98.93&50.14\\
Least squares, shuffled pairs &49.80&49.77&49.94&49.46\\
\bottomrule
\end{tabular*}
\end{table}

The tied matrix alone stayed near chance (Table~\ref{tab:core}). On XOR, the Fourier screen found both diagonal rows on all 64 maps. The guided search selected $B\in[M]$ in 25 fits. Of these, 20 had a rank-two $S$ and presented both diagonals in $SB$. In the other five, every row of $SB$ repeated the same diagonal up to sign. With the screened rows frozen, 57 of the 64 sign matrices presented both directions and seven repeated one. The screen, the search and the first layer can therefore retain different sets of directions.

\subsection{Pilot with directly trained neuron pairs}
We next drew 16 new maps at each of $q=251,257$. In addition to native training, we initialised four first-layer neurons using the top two independent pairs in \eqref{eq:feature}, with either genuine or permuted discovery labels. Their biases started at zero. The fifth neuron retained the native start. We then allowed all 67 scalar slots to change under the original local search. These three arms on four tasks gave 384 fits.

The paired start improved mean XOR test accuracy by 13.55 percentage points relative to native training, with a paired 95\% interval of $[10.62,16.67]$. It still left many errors. To check how much information the initial pairs contained, we fitted an ordinary least-squares regression on the two magnitudes and an intercept, predicting one at a fitted value of at least $1/2$. This diagnostic reached 99.31\% on XOR and 98.93\% on Magnitude. These exploratory results motivated the discrete readout in \eqref{eq:cut}. We used fresh maps for the next comparison.

\subsection{Direct supervised training and large-field screening}
We fitted the two-stage procedure on 16 maps per prime at $q=127,251,257,509$. Native search, shuffled discovery, untransformed axes, and the two true axes provide controls on the identical examples. These five arms give 1,280 fits. The native and supplied-axis arms were added after the initial comparison. The true-axis control gives $m_1,m_2$ even for XOR. It therefore tests a different representation from the selected diagonal features.

\begin{table}[htbp]
\caption{Mean test accuracy (\%) of the compact classifiers. Direct search evaluates all opposite neuron pairs. The separate large-field experiment replaces this stage with Fourier screening. Both experiments use the same fitted threshold rule.}\label{tab:direct}
\centering\small
\begin{tabular*}{\linewidth}{@{\extracolsep{\fill}}lrrrr@{}}
\toprule
Method & XOR & Disc & Magnitude & Product\\
\midrule
\multicolumn{5}{@{}l}{\emph{Direct search, 64 maps}}\\
Native local search &49.83&49.68&50.25&50.00\\
Raw axes &50.02&49.90&50.06&50.23\\
Shuffled discovery &49.97&50.18&49.99&50.03\\
Supplied axes &66.44&90.75&100.00&50.11\\
Learned pairs &100.00&90.75&100.00&50.14\\
\midrule
\multicolumn{5}{@{}l}{\emph{Fourier screening, 32 maps}}\\
Raw axes &49.94&50.24&50.00&50.61\\
Shuffled discovery &50.46&50.49&50.05&50.22\\
Screened pairs &99.97&90.73&99.98&50.54\\
\bottomrule
\end{tabular*}
\end{table}

On all 64 direct-search maps, the fitted directions matched both XOR diagonals, both Disc axes, and both Magnitude axes. For XOR, all 64 fits chose $(1,1,-H,1)$. Magnitude used $(1,-1,0,1)$ on 23 maps and the reversed difference on 41. Every XOR and Magnitude fit classified every grid point correctly. Relative to native search, mean test gains in percentage points were 50.17 $[49.83,50.50]$ on XOR, 41.08 $[40.52,41.59]$ on Disc, and 49.75 $[49.37,50.13]$ on Magnitude. For Product, the gain was 0.13 $[-0.37,0.62]$. These comparisons fix the data, while the two training procedures have different computational costs.

On Disc, supplying the axes gave the same accuracy as learning them. A linear cut on the magnitudes has a piecewise linear boundary in centred latent coordinates (Figure~\ref{fig:examples}). Across the 64 maps, mean accuracy was 90.82\% on the full grids and 90.80\% after excluding training and validation points. On Product, even the true axes gave accuracy near 50\%.

For $q=3329,3331$, we used another 16 maps per field, with three arms and four tasks giving 384 fits. The Fourier screen provided the two rows directly to the fitted readout. It matched both target directions on all 32 maps for each of XOR, Disc, and Magnitude. Test accuracy on XOR and Magnitude was close to 100\%, yet only 23 and 26 fits, respectively, were exact over the entire domain. All nine imperfect XOR fits and all six imperfect Magnitude fits had zero training error and a threshold at most zero. This is the ambiguity in Proposition~\ref{prop:boundary}. The fixed-statistic law predicts 22.37 and 22.38 perfect fits in expectation over these 32 samples, respectively.

\section{Sample size and input dimension}\label{sec:scaling}
\subsection{Nested samples on fresh maps}
We generated 432 new maps across 22 combinations of field and dimension. Each $M$ was drawn uniformly from invertible matrices subject to the condition that each raw input column has a nonzero entry in at least one of the first two rows. This prevents a wholly unused raw coordinate in the first four tasks. The design includes 128 maps in the main two-dimensional panel, 48 at three smaller two-dimensional fields, and 256 with three to eight inputs.

For each map, we drew distinct raw inputs and used nested prefixes for training. The 13 candidate sizes appear in Table~\ref{tab:samples}. We retained sizes at most $70\%$ of the domain. The test set comprised the next 4,096 inputs after the largest training prefix, or all remaining inputs when fewer were available. Each fit used only its own prefix, including for label permutations. Each test set stayed fixed across budgets and methods. All methods here used supervised screening or fixed features followed by a training-set threshold fit. We did not repeat local search.

The compact comparisons used learned pairs, shuffled discovery, raw axes, and reference features. For XOR in this study, the reference supplies the two diagonals, in contrast to the true-axis control in Table~\ref{tab:direct}. Other references supply the axes. Table~\ref{tab:main-controls} compares the controls at two budgets. We report the number of matching directions separately from test accuracy and the number of perfect grids. Exact checks enumerate the domain, including the training points.

\begin{table}[!htbp]
\caption{Main two-dimensional panel. The four percentage columns are mean test accuracies across 128 maps, 32 per prime at $127,251,257,509$. For XOR and Magnitude, \emph{Rows} counts exact directional matches and \emph{Grid} counts classifiers without a single error on the full domain. Each count is out of 128. At $n=768$ we show three decimals for XOR and Magnitude to make the residual errors visible.}\label{tab:samples}
\centering\small\setlength{\tabcolsep}{3.3pt}
\begin{tabular*}{\linewidth}{@{\extracolsep{\fill}}rrrrrrrrr@{}}
\toprule
& \multicolumn{4}{c}{Test accuracy (\%)} & \multicolumn{2}{c}{XOR} & \multicolumn{2}{c}{Magnitude}\\
\cmidrule(lr){2-5}\cmidrule(lr){6-7}\cmidrule(l){8-9}
$n$ & XOR & Disc & Magnitude & Product & Rows & Grid & Rows & Grid\\
\midrule
16&50.94&50.78&50.58&50.00&0&0&0&0\\
32&56.96&55.65&57.56&50.06&2&0&1&0\\
64&83.15&74.28&84.11&50.03&66&32&71&28\\
96&97.10&88.08&97.03&50.19&119&67&119&70\\
128&99.41&89.94&99.18&50.03&127&79&126&85\\
192&99.75&90.26&99.84&50.11&128&89&128&105\\
256&99.87&90.39&99.91&49.91&128&103&128&112\\
384&99.95&90.60&99.97&50.08&128&116&128&119\\
512&99.98&90.67&99.99&50.14&128&122&128&124\\
768&99.989&90.78&99.996&50.14&128&124&128&127\\
1,024&100.00&90.81&100.00&50.13&128&128&128&128\\
1,500&100.00&90.84&100.00&50.13&128&128&128&128\\
2,000&100.00&90.86&100.00&50.11&128&128&128&128\\
\bottomrule
\end{tabular*}
\end{table}
\FloatBarrier

\subsection{Direction recovery precedes perfect prediction}
\begin{figure}[htbp]
\centering
\includegraphics[width=\linewidth]{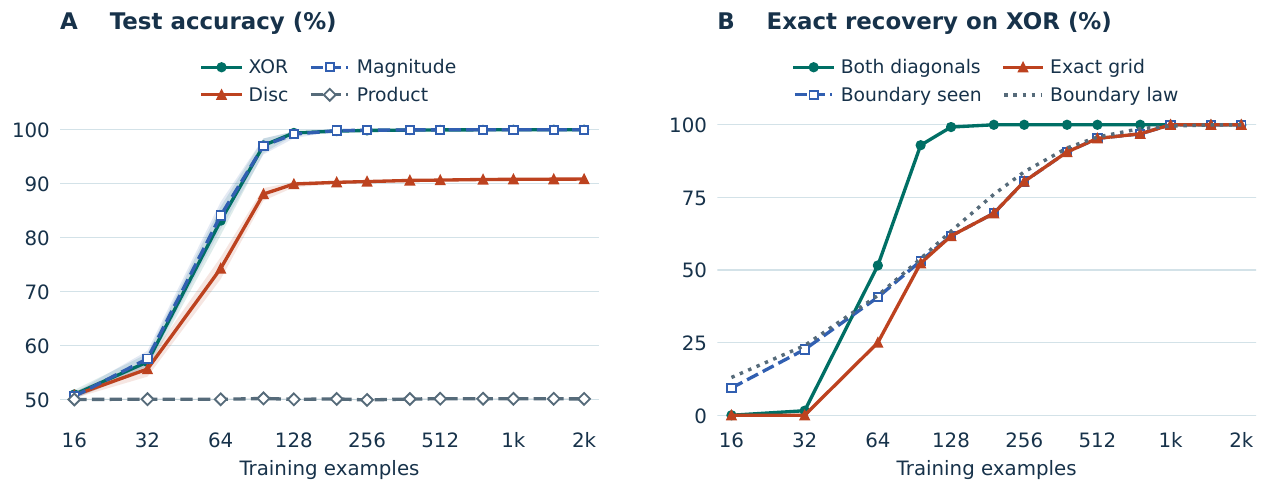}
\caption{Learning curves on the 128 main maps. A shows mean test accuracy with pointwise 95\% map bootstrap intervals. B compares the proportion of XOR maps with both diagonals, a training point at $t=0$, or a perfect grid. The dotted line averages \eqref{eq:hyper} over the four fields. That curve describes the boundary event for a fixed statistic. The axis labels 1k and 2k denote 1,024 and 2,000.}\label{fig:learning}
\end{figure}

With 64 examples, XOR and Magnitude averaged 83.15\% and 84.11\% test accuracy. With 128, they reached 99.41\% $[98.97,99.68]$ and 99.18\% $[98.43,99.69]$ (Figure~\ref{fig:learning}A). On the same examples, shuffled discovery yielded 50.07\% and 50.05\%. The reference pairs gave 99.60\% and 99.64\%. At 128 labels, both methods using genuine training signals still made errors.

The XOR exactness rate at 128 labels was $79/128=61.72\%$ with a pointwise 95\% map bootstrap interval of $[54.69,68.75]\%$. The four fields in ascending order contributed 27, 22, 22, and 8 exact fits out of 32 each. Test accuracy had a between-map standard deviation of 2.27 percentage points. Table~\ref{tab:curve} reports both endpoints across all 13 budgets.

A post hoc check of the raw examples separates the two sources of error. At 128 labels, 127 maps had both XOR diagonals and 79 had a point on the correct boundary. The 79 with both properties were exactly the 79 perfect grids. For Magnitude, the counts were 126 with the correct pair, 86 with a boundary example, and 85 with both. Again, those 85 were the perfect grids. Across all $128\times13\times2=3{,}328$ fits for these tasks, exact prediction coincided fit by fit with the conjunction of the two events. This coincidence is empirical. Equation~\eqref{eq:joint} also accounts for the possibility of a competing coefficient pair that fits all observed labels.

Both tasks first recovered the reference pairs on all 128 maps at 192 examples. Perfect prediction on all grids first occurred at 1,024 examples (Figure~\ref{fig:learning}B). These are crossings on a discrete set of tested budgets. Disc recovered both axes on 126 maps at 128 examples and on all 128 at 256, yet its mean accuracy was still 90.86\% at 2,000. Product remained close to 50\% on these fields.

\subsection{More inputs with two informative directions}
\begin{figure}[htbp]
\centering
\includegraphics[width=\linewidth]{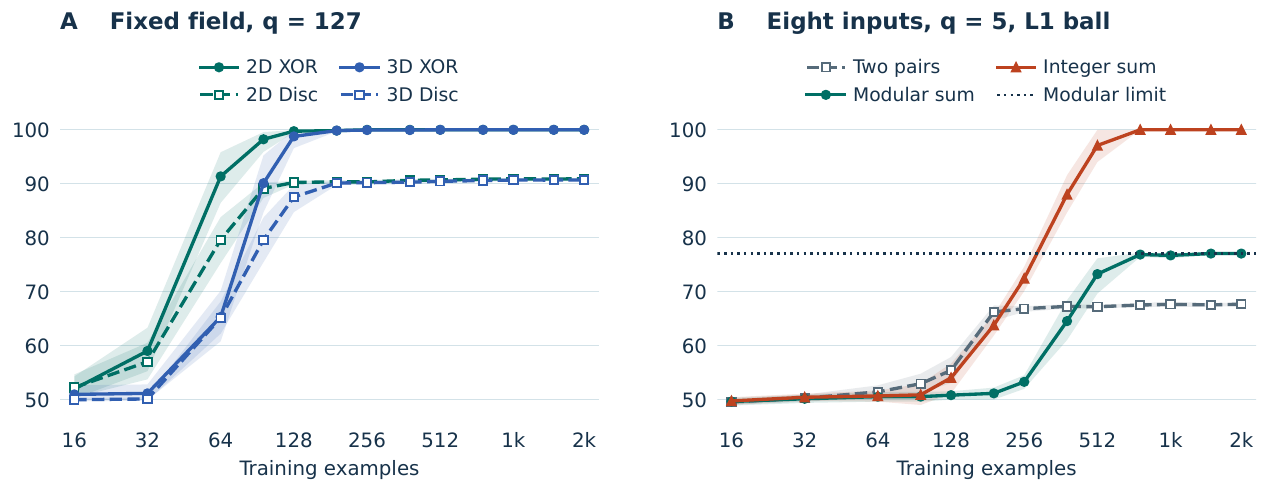}
\caption{Effects of dimension and aggregation on mean test accuracy (\%). A compares independent two- and three-input panels at $q=127$. B uses the same 16 maps at $q=5,d=8$ for all three classifiers. The dotted line is the full-population limit for the true modular sum. Shading indicates pointwise 95\% intervals. The horizontal scales follow Figure~\ref{fig:learning}.}\label{fig:dimension}
\end{figure}

At $q=127$, the number of candidate pairs increases from 8,064 to 1,024,191 when $d$ increases from two to three. At 64 labels, the XOR test mean fell from 91.36\% to 65.31\%, with both directions found on 24 of 32 and 3 of 32 maps, respectively. At 192 labels, the means were 99.85\% and 99.86\%, with all pairs recovered. The two sets of maps are independent (Figure~\ref{fig:dimension}A).

At the largest tested budget of each higher-dimensional configuration, the compact classifier made zero full-domain errors on XOR and Magnitude on each of 256 maps. Of these, 224 used 2,000 training examples. The other 32 used 384 or 768. These tasks have an informative two-dimensional subspace even when all raw coordinates contribute. For Product, performance depended on the field. With eight inputs at $q=5$, it reached 79.82\% test accuracy, versus 67.86\% for the training-majority rule. Balanced accuracy was 76.93\%. Consequently, the near-chance results in the main panel cannot be extrapolated to all primes. Table~\ref{tab:scale-panels} reports every configuration.

\Needspace{14\baselineskip}
\section{What is lost in modular aggregation?}\label{sec:limits}
\subsection{Two readouts on the same features}
A comparison of two latent coordinates can succeed while the other $d-2$ rows are unknown. To require all rows, we fitted the $\ell_1$ and $\ell_2$ balls of Table~\ref{tab:tasks}. The compact classifier retains two pairs. A second procedure retains $d$ independent pairs, producing
\[
S_D(x)=\sum_{j=1}^d g_{w_j}(x).
\]
An integer diagnostic fits the orientation and threshold of this ordinary sum. This diagnostic is outside the modular network. For the $\ell_2$ task, it still sums magnitudes, without squaring them.

After inspecting the compact and integer results, we added an exploratory wider sDNN on the same data. The first hidden width is the smallest prime $p\ge2d$, with $2d$ occupied units. Widths five and three follow. We enumerate all $q$ offsets $o$ and $q$ thresholds $\tau$ to maximise training accuracy for
\begin{equation}\label{eq:wide}
\widehat y=\ind\{\cen(S_D(x)+o)\ge\tau\}.
\end{equation}
Proposition~\ref{prop:embed} implements this rule with $p(d+6)+27$ available scalar slots. For each readout, we repeat discovery with permuted labels and also supply the true axes. Every final fit uses genuine training labels.

At the largest budget, the $d$-pair search recovered every axis up to signs and order in all 256 maps for each ball. At $q=5,d=8$, it did so on all 16 maps at 768 labels. At 384 labels, both tasks had four complete recoveries out of 16. At 512, the counts were 13 for $\ell_1$ and 12 for $\ell_2$. With 195,312 candidates at this dimension, one streaming search across all tasks and budgets took a median of 1.51 seconds per map in a five-map profile. Peak process memory was 77.98\,MiB (Table~\ref{tab:profile}).

\subsection{An exact accuracy limit}
Let $S=\sum_i u_i$ be the sum computed on the true axes. Once the selected directions match them, $S_D=S$. A network using \eqref{eq:wide} sees only the residue of $S$. To identify the information lost at this step, allow an arbitrary decision for every residue.

\begin{theorem}[Accuracy from a finite statistic]\label{th:bucket}
Let $Y$ be a deterministic binary target on a uniform domain of size $N$. For any finite statistic $R$, let $n_{r,y}$ count inputs with $R=r$ and $Y=y$. The maximum accuracy over all binary functions of $R$ is
\begin{equation}\label{eq:ceiling}
A^*(R)=\frac{1}{N}\sum_r\max(n_{r,0},n_{r,1})
=1-\frac{1}{N}\sum_r\min(n_{r,0},n_{r,1}).
\end{equation}
For $R=S\bmod q$, $A^*(R)\le A^*(S)$. Equality holds precisely when the integer sums in each residue class admit a common majority label, allowing ties.
\end{theorem}
\begin{proof}
All inputs in a fibre receive the same decision. Choosing a majority label independently in each fibre attains its largest possible count. Combining fibres cannot increase this total. More explicitly, for $b_s=n_{s,1}-n_{s,0}$ computed at the ordinary sums,
\[
A^*(S)-A^*(S\bmod q)=\frac{1}{2N}\sum_{r=0}^{q-1}
\left(\sum_{s\equiv r}|b_s|-\left|\sum_{s\equiv r} b_s\right|\right).
\]
The triangle inequality makes each term nonnegative. It is zero precisely when all nonzero imbalances in that residue have the same sign.
\end{proof}

The majority rule in \eqref{eq:ceiling} is elementary. Its usefulness here is that the entire table can be calculated before fitting. With formal variables $a,b$, put
\[
P(a,b)=1+2\sum_{j=1}^H a^j b^{j^2}.
\]
The coefficient of $a^s b^t$ in $P(a,b)^d$ counts inputs with $S=s$ and $\sum_i u_i^2=t$. Each coordinate contributes one zero or two signs of a positive magnitude. Multiplying therefore counts all ordered choices, and invertibility of $M$ preserves the counts. Summing coefficients according to $s\le c_1$ or $t\le c_2$, then grouping by $s\bmod q$, gives \eqref{eq:ceiling} without training a model.

\begin{table}[htbp]
\caption{Population counts at $q=5,d=8$. Here $P=1+2ab+2a^2b^4$ and the two positive classes are $S\le9$ and $\sum_i u_i^2\le15$. Within each pair of columns, the larger count is the best number correct in the corresponding residue.}\label{tab:residue}
\centering\small
\begin{tabular*}{.94\linewidth}{@{\extracolsep{\fill}}rrrrr@{}}
\toprule
&\multicolumn{2}{c}{$\ell_1$ ball}&\multicolumn{2}{c}{$\ell_2$ ball}\\
\cmidrule(lr){2-3}\cmidrule(l){4-5}
$S\bmod 5$ & Class 0 & Class 1 & Class 0 & Class 1\\
\midrule
0&73,728&7,617&66,560&14,785\\
1&61,184&17,936&61,184&17,936\\
2&41,216&34,304&41,216&34,304\\
3&21,504&54,016&22,624&52,896\\
4&8,192&70,928&17,152&61,968\\
\bottomrule
\end{tabular*}
\end{table}

\begin{corollary}[Attained limits in eight dimensions]\label{cor:five}
For the two targets in Table~\ref{tab:residue}, the best accuracies given $S\bmod5$ are $301{,}072/390{,}625$ and $283{,}824/390{,}625$, respectively. Both are attainable by \eqref{eq:wide} with the true axes.
\end{corollary}
\begin{proof}
For each task, take the larger of the two counts in every row of Table~\ref{tab:residue} and add these five counts. This gives the stated numerator out of $5^8$ inputs. Both majority rules predict one exactly on residues 3 and 4. In \eqref{eq:wide}, the choice $o=-2,\ \tau=1$ sends these residues to 1 and 2 and the others to $-2,-1,0$. This realises both majorities.
\end{proof}

\subsection{Observed versus attainable accuracy}
At $q=5,d=8$, we used the same 16 independently drawn maps for both tasks. Each map had a separate sample seed. At 2,000 labels, we fitted each deterministic rule once per map and task. On the 4,096 held-out inputs per map, the compact network achieved 67.67\% and 66.78\% mean test accuracy on the $\ell_1$ and $\ell_2$ balls, respectively. The wider network averaged 77.06\% and 72.71\% on those test sets. The respective paired gains were 9.39 points $[8.91,9.86]$ and 5.93 points $[5.31,6.51]$. The shuffled wide controls reached 51.56\% and 52.21\%. The integer diagnostic reached 100\% and 95.65\%. Figure~\ref{fig:dimension}B shows the learning curves for the $\ell_1$ ball. Table~\ref{tab:ball-controls} gives the matched controls for both tasks.

On all $5^8=390{,}625$ inputs, each of the 16 wider fits attained the exact full-domain limit for its task, $77.074432\%$ for $\ell_1$ and $72.658944\%$ for $\ell_2$ (Corollary~\ref{cor:five}). A held-out subset can fall on either side of this limit because its class counts within residues differ from the population counts. The across-map test standard deviations were 0.51 and 0.67 percentage points, respectively. The corresponding limits given the integer sum were 100\% and 95.584512\%. The latter is below 100\% because different sums of squares can share an ordinary sum of magnitudes. Across all 30 field, dimension, and ball combinations, the mean full-grid accuracy of the widest fitted rule at the largest budget lay within 0.34 percentage points of the appropriate modular limit (Table~\ref{tab:radial-panels}). Exact equality with the limit at that budget occurred on 181 of 256 maps for $\ell_1$ and 164 of 256 for $\ell_2$, despite complete axis recovery in every case. The limit concerns the chosen statistic of the true axes. It is not a bound for unrestricted sDNNs.

\Needspace{39\baselineskip}
\section{Discussion and Conclusion}\label{sec:conclusion}
The experiments distinguish three explanations for a poor classifier. The local optimiser may never find useful directions. A learner with the right directions may lack a labelled point that fixes the threshold. Finally, the statistic available to the classifier may merge inputs with different labels. The interventions address the first explanation, the boundary counts address the second, and the residue tables quantify the third.

\paragraph{The role of the architecture.}
Table~\ref{tab:fresh} separates initial predictions from the predictions selected by validation. On the same held-out pairs, Start minus Moves averaged 0.08 percentage points at the initial weights, before any proposal, and 20.40 after selection. The corresponding selected full-domain gap was 20.22 points. For the shallow model, the available comparison is Start versus Native, a 22.61-point full-domain gain (Table~\ref{tab:contrasts}). The common dense-basis experiment isolates the role of the starting weights within this specific optimiser. The real-valued model tests whether supplying latent inputs directly improves accuracy. Neither experiment establishes an advantage for prime widths or depth.

\paragraph{When the label budget is small.}
At 128 labels, exhaustive evaluation exposed 49 imperfect XOR fits despite 99.41\% mean test accuracy. The two-stage analysis identifies a necessary event even for a learner with a correct screen. A label on the boundary eliminates the earlier, incorrect threshold. Other coefficient pairs can still fit by chance. Their contribution to the error bound decreases exponentially in the sample size, with a rate bounded away from zero as $q$ grows, whereas the boundary occupies a fraction of order $1/q$. This distinction concerns the specified tie rule and sampling scheme.

\Needspace{6\baselineskip}
\paragraph{Limits of the evidence and future directions.}
Each fit uses a fixed invertible map and noiseless labels. The end-to-end guarantee applies to screening and threshold fitting on two tasks under uniform sampling without replacement. It gives no convergence rate for local search or Adam. We tested up to eight inputs at $q=5$ and three at $q=127$. Screening is exponential in dimension even with a streaming implementation. The Adam comparison uses one training configuration, and the added controls reuse the original blocks. The data cannot establish performance on clinical tables, robustness to label noise, or transfer to a different map. A useful next test would replace exhaustive screening by a restricted candidate set and measure the probability of omitting a true direction.

\paragraph{Conclusion.}
An invertible change of input basis preserves expressive power. In our local search experiments, the starting basis affected which projections the optimiser found. For XOR, each diagonal alone attains the best one-projection accuracy with an optimal decoder, and their magnitudes together admit an exact threshold. On XOR and Magnitude, the worst-case label budget for our two-stage procedure with its earliest-maximiser rule is of order $\min\{q^d,d\log q+q\log(1/\delta)\}$. Identifying the directions and observing the boundary contribute distinct terms. On the ball tasks, even perfect axis recovery can leave an irreducible error for a readout that retains only the sum modulo $q$. More labels can resolve an ambiguous threshold, but they cannot recover the information discarded by that readout.

\clearpage
\section*{Reproducibility}
The \href{https://github.com/Bluesman79/sDNN_FiniteFields}{\texttt{sDNN\_FiniteFields} repository} provides one Jupyter notebook for all six tasks. The release pairs the code with the inputs, fitted states, evaluation records, and performance measurements from the full study on Lilith.

\smallskip
\begingroup
\small
\renewcommand{\arraystretch}{1.24}
\begin{tabular*}{\linewidth}{@{\extracolsep{\fill}}ll@{}}
\toprule
Release & \url{https://github.com/Bluesman79/sDNN_FiniteFields/releases/tag/v1.1.0}\\
Commit & \href{https://github.com/Bluesman79/sDNN_FiniteFields/commit/a0c180812d0610f39783222d4b97bcd489f0da4d}{\texttt{a0c180812d0610f39783222d4b97bcd489f0da4d}}\\
Results archive & \href{https://github.com/Bluesman79/sDNN_FiniteFields/releases/download/v1.1.0/sDNN_FiniteFields_Reference_v1.1.0.zip}{\texttt{sDNN\_FiniteFields\_Reference\_v1.1.0.zip}}\\
Archive SHA-256 & \texttt{a959ab8dd02bc7a8c3c671b4fdaef7c6886bb411a388a0bfc5719c5b94ecec6f}\\
\bottomrule
\end{tabular*}\par
\endgroup

\paragraph{Experimental environment.}
We ran the experiments on a 16-core AMD Ryzen~9~3950X processor under Linux with Python~3.10.22 and GNU g++~13.3.0. We used NumPy~2.2.6, SciPy~1.15.3, pandas~2.2.3, and Matplotlib~3.10.8. Training used up to six concurrent CPU workers. Each search profiled in Table~\ref{tab:profile} ran in a separate process with one worker.

\paragraph{Training from scratch.}
Install the packages in \texttt{requirements.txt} and a C++17 compiler. Open \texttt{Notebooks/sDNN\_All\_Experiments.ipynb}, set \mbox{\texttt{QUICK = False}}, restart the kernel, and run all cells. The notebook generates the synthetic inputs and labels locally from the specified seeds. It requires no external data or previous results. To resume from completed blocks in \texttt{Data/}, rerun all cells with the same run label and environment. The final cell writes a ZIP file under \texttt{Results/}.

\paragraph{Experimental records.}
The supplied-map study contributes 2,304 records, the supervised experiments 4,096, and the sample-size and dimension study 146,432. The first count includes 192 repeated trajectories, and the third includes 19,200 integer readout diagnostics. Appendix~\ref{app:extra} reuses 64 blocks for 448 field-valued and 128 real-valued fits. Of the 448 field-valued fits, 192 repeat earlier trajectories. The 153,408 records include these checks. Repeated trajectories contribute no new observations to paired comparisons.

\paragraph{Reconstructing the tables and figures.}
Verify the SHA-256 digest of the results archive above, extract it into an empty directory, and run \texttt{sha256sum -c SHA256SUMS} there. Open the enclosed notebook in a fresh kernel. Run the cell headed \texttt{ANALYSE SAVED RESULTS} and all subsequent cells to rebuild Figures~1--4 and the CSV summaries for Tables~1--20 without retraining. Tables~1 and~2 describe the design. The \LaTeX{} source supplies the table labels and formatting. Table~\ref{tab:profile} uses the archived timing and memory measurements, which can vary with hardware and system load in a new run.

\paragraph{Mathematical checks.}
For Theorem~\ref{th:joint}, the notebook accounts for every nonempty training subset in three two-dimensional examples. It checks XOR at $q=3$ and $q=5$ and Magnitude at $q=5$, for a total of 67,109,373 task and subset combinations including multiplicities. The numerical bounds in Corollary~\ref{cor:joint} use exact population sums. The notebook also checks the counting and boundary inequalities in the proof of Theorem~\ref{th:order} for 84 combinations of prime and dimension. The general proofs are independent of these finite checks.

\clearpage
{\footnotesize
\interlinepenalty=10000
\setlength{\bibsep}{2pt}

}

\clearpage
\appendix
\section{Projection bound and exact construction}\label{app:proof}
\subsection{Proof of Theorem~\ref{th:projection}}
An invertible affine map permutes the points of the domain and gives a bijection on affine predictors. In dimension $d>2$, a projection involving any latent coordinate beyond the first two is uniform conditional on $(z_1,z_2)$, hence independent of the label. Its best possible accuracy is the global majority $(q^2+1)/(2q^2)$. Otherwise, each latent pair occurs $q^{d-2}$ times, so it suffices to work in latent coordinates $(x,y)$ in dimension two. Of the two classes of $C_q$, the smaller is a circular interval $A$ of length $m=(q-1)/2$. Complementing both bits leaves XOR unchanged. We can therefore use $\ind_A$ for both. Write $f=1-2\ind_A$. Then $\sum_x f(x)=1$, and $f(x)f(y)$ is the signed target, with positive sign for label zero.

An intercept or a nonzero common scaling simply relabels the fibres. A constant predictor gets at most $(q^2+1)/2$ correct. With one nonzero coefficient, the optimum is $q(q+1)/2$, by taking the majority on each fibre. With both coefficients nonzero, we may write the fibres as $x+\lambda y=t$, where $\lambda\in\F_q^\times$. Put $B=\lambda A$ and let $r(t)$ count the representations $t=a+b$ for $a\in A$ and $b\in B$. The signed imbalance on a fibre and the optimal total number of correct predictions in this direction are
\[
S(t)=\sum_y f(t-\lambda y)f(y)=q-4m+4r(t),\qquad
N_\lambda=\frac{q^2+\sum_t |S(t)|}{2}.
\]
In particular, $\sum_t S(t)=1$. For any integer $1\le h\le m$, Pollard's inequality \citep{pollard1974} gives $\sum_t\min(r(t),h)\ge h(2m-h)$. Writing $u_+=\max(u,0)$, we obtain for $0\le h\le m$
\[
E_h=\sum_t(r(t)-h)_+=m^2-\sum_t\min(r(t),h)\le(m-h)^2.
\]
At $h=0$, the inequality is an equality by direct summation. When $\lambda=1$, the two intervals coincide. The nonzero representation counts have a triangular profile $1,2,\ldots,m-1,m,m-1,\ldots,1$ up to translation, giving equality at every $h$.

The threshold for the positive part of $S$ depends on $q$ modulo four. If $q=4j+1$, then $S(t)=4(r(t)-j)+1$, so
\[
\sum_t S(t)_+=E_{j-1}+3E_j\le(j+1)^2+3j^2.
\]
If $q=4j+3$, then $S(t)=4(r(t)-j)-1$, giving
\[
\sum_t S(t)_+=3E_j+E_{j+1}\le3(j+1)^2+j^2.
\]
In either case,
\[
\sum_t|S(t)|=2\sum_t S(t)_+-1\le (q^2+1)/2,
\qquad N_\lambda\le (3q^2+1)/4.
\]
Since $A=-A$, both $\lambda=1$ and $\lambda=-1$ attain this bound. Constant and coordinate projections cannot exceed it. Dividing by $q^2$ proves the theorem. \hfill$\square$

\paragraph{Relation to earlier extremal results.}
The decoder $C_q(x+y)$ achieves this count. Indeed, $C_q(x)$ is the parity of $\cen(2x)$, so an error occurs exactly when adding the two centred representatives requires reduction back into $[-H,H]$. This is the balanced carry count studied by \citet{alon2013carries}. The general maximisation also follows from rearrangement results for linear equations in prime-order groups \citep{lev2001sums}. Our use of the bound is to give an exact benchmark against all one-projection predictors after training.

\subsection{Width-four construction for Proposition~\ref{prop:rep}}
The larger class of $C_q$ is the interval $c+\{0,\ldots,H\}$, with $c=3j+1$ when $q=4j+1$ and $c=j+1$ when $q=4j+3$. Taking canonical representatives in $\{0,\ldots,q-1\}$, put $t=z-c$ and $R(z)=\rho(t)+\rho(H-t)$. If the canonical representative of $t$ lies between zero and $H$, both arguments are nonnegative and sum to $H$. For $H<t\le2H$ in canonical form, both centred arguments are negative. Thus $R$ takes values $H$ and zero on the two classes. Four hidden units give $R(z_1)$ and $R(z_2)$ via their pairwise sums. The output score is
\[
\cen\!\left(R(z_1)-R(z_2)-1\right)=
\begin{cases}
-1 & \text{if } R(z_1)=R(z_2),\\
H-1 & \text{if } (R(z_1),R(z_2))=(H,0),\\
H & \text{if } (R(z_1),R(z_2))=(0,H).
\end{cases}
\]
The last line uses $-H-1\equiv H\pmod q$. Since $H-1\ge0$ even for $q=3$, thresholding at zero gives XOR. The model has $4d+9$ slots, hence 17 when $d=2$. \hfill$\square$

\FloatBarrier
\section{Supplied-map designs and diagnostics}\label{app:design}
\begin{table}[htbp]
\caption{Initial four-map comparison. Each cell gives mean full-domain accuracy in per cent, followed by the number of fits above $B_q$ in parentheses. Each field contributes 64 fits per map. Pooled entries summarise 256 fits per map.}
\label{tab:initial}
\centering\small
\begin{tabular*}{.98\linewidth}{@{\extracolsep{\fill}}lrrrr@{}}
\toprule
Prime $q$ & Identity & Shear & Oblique & Dense\\
\midrule
251 & 72.03 (18) & 59.75 (6) & 54.85 (0) & 50.10 (0)\\
257 & 69.13 (13) & 56.52 (0) & 57.47 (1) & 50.09 (0)\\
3329 & 67.84 (5) & 56.46 (1) & 52.97 (0) & 50.02 (0)\\
3331 & 68.40 (11) & 57.59 (0) & 54.16 (0) & 50.01 (0)\\
\cmidrule(lr){1-5}
Pooled & 69.35 (47) & 57.58 (7) & 54.86 (1) & 50.06 (0)\\
\bottomrule
\end{tabular*}
\end{table}

\paragraph{Original four-map grid.}
The original comparison used the four matrices
\begin{align*}
M_{\mathrm{identity}}&=\begin{pmatrix}1&0\\0&1\end{pmatrix},\qquad
M_{\mathrm{shear}}&=\begin{pmatrix}1&0\\1&1\end{pmatrix},\\[3pt]
M_{\mathrm{oblique}}&=\begin{pmatrix}1&-1\\2&1\end{pmatrix},\qquad
M_{\mathrm{dense}}&=\begin{pmatrix}37&101\\89&233\end{pmatrix}.
\end{align*}
We used partition identifiers 1009, 1013, 1019, 1021, 1031, 1033, 1039, and 1049 with search seeds 37, 41, 43, 47, 53, 59, 61, and 67. For partition $s$, PCG64 seeded by $[417221,s]$ drew 4,000 distinct integers from $0,\ldots,q^2-1$. Their quotients and remainders on division by $q$ gave the raw input pairs. The four maps share raw samples, initial weights, and proposal schedules. Only the labels change.

\begin{table}[htbp]
\caption{Fixed-map experiment. Cells give mean full-domain accuracy in per cent and the number of crossings in parentheses. Each map contributes 16 fits per field and intervention, or 64 when pooled. The identical entries for Both follow from the matched trajectories.}
\label{tab:pilot}
\centering\small
\begin{tabular*}{\linewidth}{@{\extracolsep{\fill}}llrrrr@{}}
\toprule
Map & Prime $q$ & Native & Start & Moves & Both\\
\midrule
$M_L$ & 251 & 50.08 (0) & 69.29 (1) & 50.34 (0) & 71.50 (1)\\
$M_L$ & 257 & 50.17 (0) & 72.74 (9) & 50.12 (0) & 72.18 (3)\\
$M_L$ & 3329 & 50.03 (0) & 72.91 (6) & 50.01 (0) & 72.91 (5)\\
$M_L$ & 3331 & 50.00 (0) & 73.60 (6) & 50.02 (0) & 72.99 (5)\\
\cmidrule(lr){2-6}
$M_L$ & Pooled & 50.07 (0) & 72.13 (22) & 50.12 (0) & 72.40 (14)\\
\midrule
$M_S$ & 251 & 52.00 (0) & 69.11 (2) & 51.39 (0) & 71.50 (1)\\
$M_S$ & 257 & 51.73 (0) & 71.22 (8) & 50.96 (0) & 72.18 (3)\\
$M_S$ & 3329 & 52.70 (0) & 73.55 (6) & 52.06 (0) & 72.91 (5)\\
$M_S$ & 3331 & 53.51 (0) & 73.17 (5) & 50.57 (0) & 72.99 (5)\\
\cmidrule(lr){2-6}
$M_S$ & Pooled & 52.49 (0) & 71.76 (21) & 51.25 (0) & 72.40 (14)\\
\bottomrule
\end{tabular*}
\end{table}

\paragraph{Fixed-map factorial design.}
For each field, we crossed partition identifiers 1061, 1063, 1069, and 1087 with search seeds 71, 73, 79, and 83. The same latent pairs were used across maps. To describe variation across the two factors, we independently resampled the four split levels and four search levels with replacement, preserving the pairing and reusing indices across fields \citep{owen2007pigeonhole}. We enumerated all $(4^4)^2=65{,}536$ ordered resamples.

\paragraph{Fresh maps.}
For $i=0,\ldots,15$ and each $q$, PCG64 seeded by $[71227,q,i]$ drew independent uniform entries until the first invertible matrix. The partition identifier was $s=800000+100q+i$, and the optimiser seed was $900000+100q+i$. In both latent designs, PCG64 seeded by $[62027,q,s]$ sampled 4,000 integers without replacement from $0$ to $q^2-1$. Quotient and remainder by $q$ give the latent pair.

\paragraph{Matched random draws.}
For the fixed-map and fresh-map controls, we initialise Python's \texttt{random.Random} with the optimiser seed. In each layer, we draw signs one output unit at a time, in input order within a unit, then draw the biases. We list the parameter slots in the same order. At each of the 10,000 steps, we draw a slot, an increment magnitude, and a replacement value. All arms within an architecture use the same draws in each block. Different architectures consume different numbers of draws, so we pair them by latent examples and seed identifier.

\begin{table}[htbp]
\small
\centering
\caption{Full-domain accuracy on 16 fresh maps per prime. Differences are paired means in percentage points (Start minus Moves), with 95\% bootstrap intervals. Crossings count Start fits above $B_q$. No Moves fit exceeded the bound.}
\label{tab:byfield}
\begin{tabular*}{\linewidth}{@{\extracolsep{\fill}}lrrrrr@{}}
\toprule
Field & Start (\%) & Moves (\%) & Difference & 95\% interval & Crossings\\
\midrule
251&72.95&50.21&22.74&$[19.39,26.34]$&5/16\\
257&71.25&50.07&21.17&$[17.53,24.72]$&6/16\\
3329&66.85&50.00&16.85&$[13.64,20.04]$&3/16\\
3331&70.12&50.00&20.12&$[17.18,22.82]$&4/16\\
\midrule
Pooled&70.29&50.07&20.22&$[18.60,21.87]$&18/64\\
\bottomrule
\end{tabular*}
\end{table}

\paragraph{Uncertainty across fresh blocks.}
For each contrast, we take the difference between the two arms within each block. Let $d_{qi}$ denote this difference in block $i$ for prime $q$. The pooled estimate gives equal weight to all four primes,
\[
\widehat\Delta = \frac{1}{4}\sum_{q\in\{251,257,3329,3331\}}
\left(\frac{1}{16}\sum_{i=0}^{15}d_{qi}\right).
\]
In each bootstrap replicate, we sample 16 block indices with replacement within each field, retaining both arms of every selected pair. We report the 2.5th and 97.5th percentiles of 10,000 replicates. This procedure captures variation across joint draws of the map, sample, and optimiser seed under the specified design. The four primes remain fixed.

\paragraph{Independent counts.}
The controls repeated 192 trajectories from the factorial experiment on $M_L$ across Native, Start, and Moves. They added 128 fixed-map fits and 448 fresh-map fits. Two scoring implementations agreed on the confusion matrices of all 768 selected networks across 4,282,915,584 evaluations of network predictions. The replays are checks of existing trajectories. We count each observation once within a comparison. The subsequent initial-state analysis reconstructed all sampled test sets and matched every selected test count before computing the initial predictions.

\paragraph{Testing for one projection.}
For each saved classifier, we checked the positive count and the rank of the input weight matrix over its field. These tests left 19 of the 768 selected states unresolved. For this two-dimensional diagnostic, we computed their binary prediction grids and examined the $q+1$ possible period directions represented by $(0,1)$ and $(1,k)$ for $k\in\F_q$. A mismatch at any point eliminates that period. We verified every surviving period by equality of the complete grid with its cyclic translation. Of the 19 cases, 18 admitted a period. This post hoc diagnostic uses the predictions alone and does not change model selection.

\section{Why marginal screening selects the XOR diagonals}\label{app:rank}
\subsection{Conditional variance for a scalar projection}
We complete the proof of Theorem~\ref{th:ranking}. Express $L$ in latent coordinates. A nonzero coefficient on any coordinate after the second makes $L$ independent of $Y$. For a projection involving one of the first two coordinates alone, $\eta_L$ takes the two values $H/q$ and $(H+1)/q$ with probabilities $H/q$ and $(H+1)/q$ in some order. Its variance is $H(H+1)/q^4$.

For $L=z_1\pm z_2$, $\eta_L=2\magq{L}/q$. A uniform residue $T$ satisfies
\[
\mathbb E\magq{T}=\frac{H(H+1)}{q},\qquad
\mathbb E\big[\magq{T}^2\big]=\frac{H(H+1)}{3}.
\]
Its diagonal conditional mean therefore has variance $H(H+1)(q^2+3)/(3q^4)$, strictly larger than the one-axis value.

It remains to consider projections involving both coordinates with nonzero coefficients. Rescale to $z_1+\lambda z_2$. As in Appendix~\ref{app:proof}, write $A$ for the smaller bit class and $r(t)$ for the number of representations of $t$ as an element of $A$ plus one of $\lambda A$. The number of disagreeing pairs on this fibre is $2(H-r(t))$. Since $\sum_t r(t)=H^2$, maximising the conditional-mean variance is equivalent to maximising $\sum_t r(t)^2$. For integers $0\le r\le H$,
\[
r^2=r+2\sum_{j=1}^{H-1}(r-j)_+ .
\]
The bounds on $E_j$ from Appendix~\ref{app:proof} are simultaneous equalities for $\lambda=1$, so this projection maximises the second moment.

For $H\ge2$, equality requires $E_{H-1}=1$, hence $r(t)=H$ on some fibre. Thus $\lambda A=t-A$, a circular interval. Translating $A$ by one leaves an overlap of size $H-1$. Scaling by $\lambda$ shows that translating the interval $\lambda A$ by $\lambda$ also leaves $H-1$ elements in common. A length-$H$ circular interval in a group of order $2H+1$ overlaps its translate by $\lambda$ in exactly $H-\magq{\lambda}$ points. Consequently $\lambda=\pm1$. When $H=1$, these are already the only nonzero choices. This proves the claimed equality condition.

\subsection{Proof of Theorem~\ref{th:sample}}
For every candidate, consider the three variables $U_w,U_w^2,U_wY$, together with the common label $Y$. All belong to $[0,1]$. The without-replacement version of Hoeffding's inequality \citep{hoeffding1963} and a union bound show that, except on an event of probability at most $2(3K+1)e^{-2n\epsilon^2}$, all $3K+1$ sample means are within $\epsilon$ of their population values. We use empirical moments normalised by $n$ throughout.

On this event, write $v=v_q$, $c=\Cov(U_w,Y)$, and use hats for sample quantities. The product of two means in $[0,1]$ changes by at most $2\epsilon$, so
\[
|\widehat v-v|\le3\epsilon,\qquad
|\widehat c-c|\le3\epsilon,\qquad
\widehat v\ge v/2 .
\]
By Cauchy--Schwarz, $|c|/\sqrt v\le1/2$. Therefore
\begin{align*}
\left|\frac{|\widehat c|}{\sqrt{\widehat v}}-\frac{|c|}{\sqrt v}\right|
&\le \frac{3\epsilon}{\sqrt{v/2}}+
\frac{|c|}{\sqrt v}\,
\frac{|\widehat v-v|}{\sqrt{\widehat v}(\sqrt v+\sqrt{\widehat v})}\\
&\le \left(3\sqrt{2/v}+\frac{3}{2v}\right)\epsilon .
\end{align*}
The denominator in the second term is at least $(1/\sqrt{2}+1/2)v>v$. The strict gap ranks both reference pairs above every other row. This excludes constant sample labels, which would give zero covariances throughout. Dividing by the empirical label standard deviation preserves the order. The two rows are linearly independent and both survive the rank test. \hfill$\square$\par

\section{Population ranking and finite-sample bounds for two tasks}
\subsection{Proof of Theorem~\ref{th:mag}}\label{app:mag}
Write $a=\mathbb E u$, $V=\Var(u)$, and $p=\Pr(u>v)$. Summing the multiplicities $1,2,\ldots,2$ gives
\[
a=\frac{q^2-1}{4q},\qquad V=\frac{(q^2-1)(q^2+3)}{48q^2},
\qquad p=\frac{(q-1)^2}{2q^2}.
\]
All nonzero rows have the same feature variance, so we can compare absolute covariances. Since
\[
\mathbb E[Y\mid u]=(2u-1+\ind\{u=0\})/q,\qquad
\mathbb E[Y\mid v]=1-(2v+1)/q,
\]
the covariances with $u,v$ are $c_1=2V/q-a/q^2$ and $-c_2=-2V/q$, respectively, with $0<c_1<c_2$.

\paragraph{Rescaled axes.}
For $\alpha\neq0,\pm1$, let $u'=\magq{\alpha z_1}$ and $k=\Cov(u',u)$. Each nonzero residue changes magnitude, whereas at zero both features vanish. Therefore
\[
V-k=\tfrac12\mathbb E[(u-u')^2]\ge\frac{q-1}{2q},\qquad
V+k=\tfrac12\mathbb E[(u+u'-2a)^2]\ge\frac{2a^2}{q}.
\]
Both bounds exceed $a/q$ for $q\ge5$. Hence $|k|<V-a/q$. The rescaled first and second axes have covariances $2k/q-a/q^2$ and $-2k/q$, using the conditional means above and independence of the other coordinate. Both absolute values are below $c_1$.

\paragraph{Mixed projections.}
A row involving an unused latent coordinate is independent of the label. For $\alpha\beta\neq0$, set $L=\alpha z_1+\beta z_2$ and $L'=\alpha z_1-\beta z_2$. Reflection of $z_2$ preserves $Y$, so the two magnitudes have the same covariance $c$ with $Y$. Any two of $z_1,z_2,L,L'$ are independent, since their coefficient rows have rank two. Projecting $Y-p$ onto the four orthogonal centred magnitudes gives
\[
c_1^2+c_2^2+2c^2\le Vp(1-p).
\]
Direct substitution gives
\[
3c_1^2+c_2^2-Vp(1-p)
=\frac{(q-3)(q-1)^2(q+1)(q^4+4q^3-24q-9)}{576q^6}>0
\]
for $q\ge5$. Thus $|c|<c_1$. At $q=3$, the two positive latent pairs have $z_1=\pm1$ and $z_2=0$, so $u$ and $\magq{z_1+z_2}$ have the same mean and covariance with $Y$. \hfill$\square$

\subsection{Proof of Corollary~\ref{cor:joint}}\label{app:cert}
We bound the sampling fluctuations directly at the score scale. Write $Z=2Y-1$, $\mu=(H+1)/q$, $T_w=g_w/H-\mu$, $B=\mathbb E T_w^2$, $V_2=\Var(T_w^2)$, and $S_w=\mathbb E[T_w Z]$. In this subsection, $d=2$ and $q$ belongs to the four stated primes. Bars denote averages over the sampled inputs. The ranking compares
\[
\frac{|\overline{T_w Z}-\bar T_w\bar Z|}
{\sqrt{\overline{T_w^2}-\bar T_w^2}},
\]
since the empirical standard deviation of $Z$ is common to every row. The event used below guarantees nonzero variance for every feature and for $Z$.

\paragraph{Population calculation.}
In latent coordinates, enumerate the rows $a(1,b)$ for $1\le a\le H$, $b\in\F_q$, and $a(0,1)$ for $1\le a\le H$. For the first type, put $h_b(t)=\sum_y Z(t-by,y)$, where $Z$ is evaluated at the indicated latent coordinates. Then
\[
S_{a(1,b)}=\frac{\sum_t(q\magq{at}-H(H+1))h_b(t)}{Hq^3}.
\]
For the vertical line, use $h_\infty(t)=\sum_x Z(x,t)$. This calculation uses integer sums over the known target, independently of any sampled training sets. Invertibility of $M$ permutes the sign pairs. For each of the eight field and task combinations, the sums give
\begin{align*}
\mu&\le0.504,\qquad |\mathbb E Z|\le0.016,\qquad
0.0836\le B\le0.0847,\\
V_2&\le0.0058,\qquad \max(B,\mu^2-B)\le0.171.
\end{align*}
On both reference rows, $0.1669\le |S_w|\le0.169$ and $B-S_w^2\le0.057$. Exactly eight non-reference sign pairs have $|S_w|>0.030$, all at most $0.057$. The companion notebook checks each comparison by integer or rational arithmetic.

\paragraph{Separating empirical scores.}
Require $|\bar Z-\mathbb E Z|\le0.12$, $|\bar T_w|\le0.062$, and $|\overline{T_w^2}-B|\le0.016$ simultaneously. Then the absolute centring correction is at most $e=0.062(0.12+0.016)$. On each reference row, allow a deviation of at most $0.0283$ in $\overline{T_w Z}$ against the sign of $S_w$. For each of the eight stronger competitors, require a two-sided deviation of at most $0.038$, and for each remaining competitor at most $0.065$. The reference and competing scores are then separated, since
\[
\frac{0.1669-0.0283-e}{\sqrt{0.0847+0.016}}>0.41>
\frac{0.095+e}{\sqrt{0.0836-0.016-0.062^2}} .
\]
This gives a strict ranking across the two groups independently of the rule for ties within them.

\paragraph{Probability of a deviation.}
For a centred variable with variance at most $v$ and absolute value bounded by $c$, let
\[
b_n(x,v,c)=\exp\!\left(-\frac{nx^2}{2(v+cx/3)}\right).
\]
This bounds a single tail of its sample mean. Indeed, Taylor expansion with $k!\ge2\cdot3^{k-2}$ for $k\ge2$ bounds the log moment generating function of one draw by $v\lambda^2/[2(1-c\lambda/3)]$ for $0<\lambda<3/c$. The exponential moment of the sum without replacement is bounded by that of independent draws by convex comparison \citep{hoeffding1963,bardenet2015}. Exponential Markov with $\lambda=x/(v+cx/3)$ gives the stated tail.

There are at most $129{,}540$ candidate pairs. For $T_w Z$, the variance is $B-S_w^2$ and the centred absolute bound is $\mu+|S_w|$. For $T_w^2$, the latter bound is $\max(B,\mu^2-B)$. Applying Hoeffding to $Z\in[-1,1]$ and the preceding tail bound to the other variables gives
\begin{align*}
p_{\rm sel}\le{}&2e^{-n(0.12)^2/2}
+259{,}080\big[b_n(0.062,0.0847,0.504)+b_n(0.016,0.0058,0.171)\big]\\
&+2b_n(0.0283,0.057,0.673)+16b_n(0.038,0.0847,0.561)\\
&+259{,}060b_n(0.065,0.0847,0.561).
\end{align*}
Since $m/N\ge1016/509^2$ and $r/N\ge0.249$, the other two terms in \eqref{eq:joint} sum to at most $\exp(-1016n/509^2)+3563\exp(-0.249n)$. For each exponential, we use $e^{-x}\le(\sum_{j=0}^{64}x^j/j!)^{-1}$ for $x\ge0$. The notebook adds these rational upper bounds on failure, subtracts from one, and rounds down to eight decimal places. This gives $0.95770048$ at $n=960$ and $0.97135904$ at $n=1{,}024$. The release records the eight population summaries in \href{https://github.com/Bluesman79/sDNN_FiniteFields/blob/a0c180812d0610f39783222d4b97bcd489f0da4d/reference/certificate/population_checks.csv}{\texttt{population\_checks.csv}} and the probability bounds in \href{https://github.com/Bluesman79/sDNN_FiniteFields/blob/a0c180812d0610f39783222d4b97bcd489f0da4d/reference/certificate/uniform_bounds.csv}{\texttt{uniform\_bounds.csv}} under \texttt{reference/certificate/}. \hfill$\square$

\subsection{Proof of Theorem~\ref{th:order}}\label{app:order}
We first show that neither the number of candidates nor the field size forces the population gap to vanish. Use the two diagonal residues for XOR and the two axis residues for Magnitude as the first two coordinates. Complete them to a basis. Write $a,V$ for the mean and variance of a uniform residue's magnitude as in Appendix~\ref{app:mag}. Recall that $R_w$ uses the feature standard deviation only. Put
\[
c_q=\frac{2\sqrt V}{q},\qquad \eta_q=\frac{6}{q^2+3}.
\]
The two reference scores are $c_q,c_q$ for XOR and $(1-\eta_q)c_q,c_q$ for Magnitude, by the conditional means in Theorem~\ref{th:ranking} and Appendix~\ref{app:mag}. For $q\ge11$, we have $0.288<c_q<0.292$ and $\eta_q<0.049$, so both scores exceed $0.273$.

\paragraph{Rows mixing coordinates.}
For either target, the label depends only on the two reference magnitudes. Reflection in either reference coordinate preserves it. As in Appendix~\ref{app:mag}, a row mixing both coordinates and its reflection therefore have equal scores. Their centred features, together with the centred reference features, are pairwise orthogonal. If $R_1,R_2$ are the reference scores, this gives the general inequality
\[
2R_w^2\le\Var(Y)-R_1^2-R_2^2.
\]
It holds for any binary function of the two magnitudes. Here the right side is at most $1/4-0.273^2-0.288^2$, so $R_w<0.216$. Rows involving any additional coordinate score zero.

\paragraph{Rescaled rows.}
For uniform $t\in\F_q$, set $h(t)=(\magq{t}-a)/\sqrt V$ and $\phi(t)=\sqrt2\cos(2\pi t/q)$. Both have unit norm under the uniform inner product. With $A=\langle h,\phi\rangle$,
\[
A=-\frac{\sqrt2}{4q\sqrt V\sin^2(\pi/(2q))},\qquad
A^2\ge\frac{96}{\pi^4(1+2/q^2)}>0.91\quad(q\ge11).
\]
Indeed, the second difference $f(t+1)+f(t-1)-2f(t)$ of $f(t)=\magq{t}$ equals $2$ at zero, $-1$ at $\pm H$, and zero elsewhere. The same operator is self-adjoint and multiplies $\phi$ by $-4\sin^2(\pi/q)$. Taking their inner product gives the formula, and $\sin x\le x$ together with the value of $V$ yields the bound.

Write $h=A\phi+e$, so $\|e\|<0.30$. For $\alpha\neq0,\pm1$, the cosines at frequencies $1$ and $\alpha$ are orthogonal by summing the geometric series. Multiplication by $\alpha$ preserves the uniform law. Expanding the inner product and applying Cauchy--Schwarz to the three remaining terms gives
\[
|\langle h(t),h(\alpha t)\rangle|\le2\|e\|+\|e\|^2<0.69.
\]
For XOR, the conditional mean is linear in the reference magnitude, so the rescaled row scores at most $0.69c_q$. For Magnitude, the contribution of the indicator at zero is at most $a/(q^2\sqrt V)=\eta_q c_q$. Thus, any rescaling other than a sign scores below $(0.69+0.049)0.292<0.216$. Together, these cases give $\Delta_q>0.05$ for $q\ge11$. At $q=5,7$, both gaps are positive by Theorems~\ref{th:ranking} and~\ref{th:mag}. Taking the minimum over these finitely many exceptions preserves a positive absolute lower bound.

\paragraph{Sufficiency.}
Since $v_q=V/H^2\ge1/12$, the $\epsilon$ in Theorem~\ref{th:joint} is bounded away from zero. We have $\log K\le d\log q$, $m/N\ge1/q$, and $r/N\ge1/5$. Substitution into \eqref{eq:budget} proves the required upper bound, including the cap at $N$.

\paragraph{Necessity for identifying the pair.}
Choose $M$ uniformly among invertible matrices, independently of the unlabelled sample. The ordered reference rows are uniform among independent pairs, since the invertible transformation from axes to diagonals preserves this distribution. Passing to signs and order leaves
\[
J=\frac{(q^d-1)(q^d-q)}{8}
\]
equally likely pairs. For each fixed sample of inputs, any learner receiving only the $n$ binary labels can output at most $2^n$ different pairs, for each fixed realisation of its internal randomness. Its average probability of recovering the pair is at most $2^n/J$. Since $N=q^d\ge25$ and $q/N\le1/5$, we have $J/2=(N-1)(N-q)/16\ge(6/125)N^2\ge N$. A guarantee for every map thus requires $n\ge\log_2((1-\delta)J)\ge\log_2 N\ge d\log q$.

\paragraph{Necessity for the specified threshold rule.}
When $n\le N/4$, Theorem~\ref{th:joint} and $m/N\le2/q$ give
\[
\Pr(F)\ge D_n(m)=\prod_{i=0}^{n-1}\left(1-\frac{m}{N-i}\right)
\ge\left(1-\frac{8}{3q}\right)^n\ge e^{-6n/q}.
\]
The last step uses $-\log(1-x)\le x/(1-x)$ and $8/(3q-8)\le6/q$ for $q\ge5$. Thus, for $n\le N/4$, any admissible budget satisfies $q\log(1/\delta)\le6n$ and hence $d\log q+q\log(1/\delta)\le7n$. Otherwise, $N<4n$. In either case,
\[
n_*(q,d,\delta)\ge\tfrac17\min\{N,\ d\log q+q\log(1/\delta)\}.
\]
This holds without assuming that success probability increases with $n$. \hfill$\square$\space\space

\section{Supervised experiments and numerical checks}\label{app:protocol}
\paragraph{Two-dimensional follow-up.}
For each field and block $i$, NumPy PCG64 seeded by $[8122701,q,i]$ drew independent uniform entries until the first invertible matrix. An independent generator seeded by $[8122702,q,i]$ sampled 4,000 integers without replacement from $0,\ldots,q^2-1$. Quotient and remainder by $q$ give raw coordinates, in contrast to the latent sampling of the supplied-map interventions. The shuffled control used $[8122704,q,i]$ to permute the first 2,000 indices. The optimiser seed was $3100000+100q+i$. A further stream $[8122703,q,i]$ supplied the tied matrix slot and joint candidate index at each scheduled step. For guided proposals, row order runs through original and reversed. Within each order, the signs are $(+,+),(+,-),(-,+),(-,-)$, alternating the direct and half-sum forms for each sign choice. The first input step is guided.

\begin{table}[htbp]
\caption{Accounting for the 4,096 network fits in Section~\ref{sec:discovery}. Each panel uses all four two-coordinate tasks. The least-squares diagnostics use the pilot features and are excluded from the network count.}\label{tab:accounts}
\centering\small
\begin{tabular*}{\linewidth}{@{\extracolsep{\fill}}llrrrr@{}}
\toprule
Panel & Primes & Blocks $i$ & Maps & Arms & Fits\\
\midrule
Local search & 251, 257, 3329, 3331 & 0--15 & 64 & 8 & 2,048\\
Neuron pilot & 251, 257 & 16--31 & 32 & 3 & 384\\
Direct search & 127, 251, 257, 509 & 32--47 & 64 & 5 & 1,280\\
Fourier & 3329, 3331 & 32--47 & 32 & 3 & 384\\
\bottomrule
\end{tabular*}
\end{table}

\paragraph{Fourier implementation.}
For raw training inputs $x_j$ and labels $y_j$, the screen takes the modulus of
\[
\sum_{j=1}^n(y_j-\bar y)\exp\!\left(-2\pi\mathrm{i}\,w x_j/q\right).
\]
We used a real-input two-dimensional transform and ignored zero frequency. Conjugate rows count once. We chose the first maximum in array order, removed its span, and repeated. The pilot least-squares fit used the minimum-norm solution with an intercept and two initial magnitudes. Its positive decision threshold was $1/2$.

\paragraph{Dimension and sample-size runs.}
Set $s_0=271220265$. For block $b=0,\ldots,B-1$ with $B$ maps (Table~\ref{tab:scale-panels}), PCG64 seeds $[s_0,1,q,d,b]$ and $[s_0,2,q,d,b]$ generate the matrix and sample. Section~\ref{sec:scaling} gives the matrix rejection rule. Expand distinct integers from $0,\ldots,q^d-1$ in base $q$, most significant digit first. Seed the discovery permutation by $[s_0,3,q,d,b,n]$. At $q=127$, the three-input panel allows comparison with the original dimension.

The ordinary sum diagnostic tests $\ind\{S_D\ge j\}$ then $\ind\{S_D<j\}$, each for $j=0,\ldots,dH+1$ in ascending order. The modular readout tests offsets $0,\ldots,q-1$, each with thresholds $-H,\ldots,H$ in order. All rules retain the first training-accuracy maximiser. Tasks and prefixes share projection calculations, but each score uses only the inputs and labels in its training prefix.

\paragraph{Run counts and dependence.}
Including controls, 108,032 compact fits, 19,200 wider fits, and 19,200 integer diagnostics give 146,432 records on 432 equally weighted maps. Prefixes, controls, and tasks share data within a map. Balanced accuracy averages the two class recalls. The training-majority rule breaks ties in favour of class zero.

\paragraph{Uncertainty.}
We resampled maps within each prime and dimension, preserving paired methods and complete learning curves. Intervals use the 2.5th and 97.5th percentiles of 10,000 resampled means or paired differences, without multiplicity correction. A zero-width interval at 100\% describes the observed fits alone. Full-grid percentages average per-map proportions even across fields of different sizes.

\paragraph{Independent evaluation.}
For all 4,096 fits in Section~\ref{sec:discovery}, a second implementation verified confusion counts in latent coordinates on the 4,000 sampled inputs. Separate threshold evaluations reproduced the full-grid confusion counts for all 1,408 restricted networks. In the scaling study we compared network outputs with the corresponding scalar rules in 680,465,280 sampled evaluations, counting repeats across fits. The 10,368 full-grid evaluations comprised 9,344 learned compact rules, 512 wider rules and 512 integer-sum diagnostics. They cover every retained budget in two dimensions and the largest budget on each higher-dimensional map.

\paragraph{Independent direction selection.}
We sorted all scores and repeated elimination over $\F_q$ for block zero at $(q,d)=(11,2)$, $(11,3)$, $(17,3)$, $(5,4)$, $(5,5)$, $(11,4)$, and $(127,2)$. All 812 ranked sets agreed, including shuffled controls. Independent coefficient counts from $P(a,b)^d$ reproduced all 30 modular ceilings. We counted boundary points at $t=0$ on each stored prefix after fitting.

\clearpage
\section{Results by field and dimension}\label{app:all}
\begin{table}[!htbp]
\centering
\caption{Compact sDNN at the largest training budget for each field and input dimension. Accuracies are percentages on a fixed, disjoint test set, averaged equally over maps. Train and Test give examples per map. Each candidate pair represents a direction and its negative. The last column uses the majority class in the product training set.}
\label{tab:scale-panels}
\footnotesize
\setlength{\tabcolsep}{3.0pt}
\renewcommand{\arraystretch}{1.18}
\begin{tabular*}{\linewidth}{@{\extracolsep{\fill}}rrrrrrrrrrr@{}}
\toprule
\multicolumn{6}{c}{Experimental design} & \multicolumn{4}{c}{Test accuracy (\%)} & \multicolumn{1}{c}{Product}\\
\cmidrule(lr){1-6}\cmidrule(lr){7-10}\cmidrule(l){11-11}
$q$ & $d$ & Maps & Train & Test & Pairs & XOR & Disc & Magnitude & Product & Majority \\
\midrule
5 & 4 & 16 & 384 & 241 & 312 & 100.00 & 83.43 & 100.00 & 77.62 & 67.58 \\
5 & 5 & 16 & 2\,000 & 1\,125 & 1\,562 & 100.00 & 83.92 & 100.00 & 78.80 & 67.64 \\
5 & 6 & 16 & 2\,000 & 4\,096 & 7\,812 & 100.00 & 83.93 & 100.00 & 79.85 & 68.03 \\
5 & 7 & 16 & 2\,000 & 4\,096 & 39\,062 & 100.00 & 83.93 & 100.00 & 80.01 & 67.99 \\
5 & 8 & 16 & 2\,000 & 4\,096 & 195\,312 & 100.00 & 84.13 & 100.00 & 79.82 & 67.86 \\
\addlinespace[2.7pt]
11 & 2 & 16 & 64 & 57 & 60 & 100.00 & 92.98 & 100.00 & 49.89 & 46.82 \\
11 & 3 & 16 & 768 & 563 & 665 & 100.00 & 93.55 & 100.00 & 59.34 & 48.85 \\
11 & 4 & 16 & 2\,000 & 4\,096 & 7\,320 & 100.00 & 93.40 & 100.00 & 60.89 & 50.14 \\
11 & 5 & 16 & 2\,000 & 4\,096 & 80\,525 & 100.00 & 93.48 & 100.00 & 62.95 & 50.18 \\
11 & 6 & 16 & 2\,000 & 4\,096 & 885\,780 & 100.00 & 93.52 & 100.00 & 63.46 & 49.70 \\
\addlinespace[2.7pt]
17 & 2 & 16 & 192 & 97 & 144 & 100.00 & 87.82 & 100.00 & 51.29 & 56.25 \\
17 & 3 & 16 & 2\,000 & 2\,913 & 2\,456 & 100.00 & 88.83 & 100.00 & 61.11 & 55.83 \\
17 & 4 & 16 & 2\,000 & 4\,096 & 41\,760 & 100.00 & 88.85 & 100.00 & 61.98 & 55.61 \\
17 & 5 & 16 & 2\,000 & 4\,096 & 709\,928 & 100.00 & 88.91 & 100.00 & 62.22 & 55.40 \\
\addlinespace[2.7pt]
31 & 2 & 16 & 512 & 449 & 480 & 100.00 & 90.09 & 100.00 & 49.83 & 48.98 \\
31 & 3 & 16 & 2\,000 & 4\,096 & 14\,895 & 100.00 & 90.74 & 100.00 & 55.41 & 50.14 \\
31 & 4 & 16 & 2\,000 & 4\,096 & 461\,760 & 100.00 & 90.25 & 100.00 & 55.29 & 50.13 \\
\addlinespace[2.7pt]
127 & 2 & 32 & 2\,000 & 4\,096 & 8\,064 & 100.00 & 90.92 & 100.00 & 50.32 & 49.91 \\
127 & 3 & 32 & 2\,000 & 4\,096 & 1\,024\,191 & 100.00 & 90.70 & 100.00 & 50.03 & 50.10 \\
\addlinespace[2.7pt]
251 & 2 & 32 & 2\,000 & 4\,096 & 31\,500 & 100.00 & 90.97 & 100.00 & 50.26 & 50.15 \\
\addlinespace[2.7pt]
257 & 2 & 32 & 2\,000 & 4\,096 & 33\,024 & 100.00 & 90.74 & 100.00 & 50.00 & 50.07 \\
\addlinespace[2.7pt]
509 & 2 & 32 & 2\,000 & 4\,096 & 129\,540 & 100.00 & 90.81 & 100.00 & 49.85 & 50.01 \\
\bottomrule
\end{tabular*}
\end{table}

\begin{table}[!htbp]
\centering
\caption{Mean test accuracy (\%) for the 128 maps in Table~\ref{tab:samples}. Reference gives the true diagonals for XOR and the two latent axes otherwise. Shuffling affects only direction selection. All four procedures fit the final threshold using the original labels.}
\label{tab:main-controls}
\footnotesize
\renewcommand{\arraystretch}{1.1}
\begin{tabular*}{\linewidth}{@{\extracolsep{\fill}}rlrrrr@{}}
\toprule
$n$ & Directions & XOR & Disc & Magnitude & Product\\
\midrule
128 & Raw axes & 49.95 & 50.00 & 50.06 & 50.06 \\
& Shuffled labels & 50.07 & 49.84 & 50.05 & 49.99 \\
& Reference & 99.60 & 90.28 & 99.64 & 50.17 \\
& Learned & 99.41 & 89.94 & 99.18 & 50.03 \\
\midrule
2,000 & Raw axes & 49.99 & 49.87 & 49.96 & 50.04 \\
& Shuffled labels & 49.98 & 50.00 & 50.21 & 50.13 \\
& Reference & 100.00 & 90.86 & 100.00 & 50.26 \\
& Learned & 100.00 & 90.86 & 100.00 & 50.11 \\
\bottomrule
\end{tabular*}
\end{table}

\clearpage
\begin{table}[!htbp]
\centering
\caption{Tasks that depend on all coordinates, using the same samples as Table~\ref{tab:scale-panels}. Each block gives mean test accuracies (\%) for the compact network, the wider network, and the ordinary integer sum. The two rightmost columns of each block compare the wider network on the entire grid with the maximum accuracy attainable from the sum of the true magnitudes modulo~$q$.}
\label{tab:radial-panels}
\footnotesize
\setlength{\tabcolsep}{2.6pt}
\renewcommand{\arraystretch}{1.18}
\begin{tabular*}{\linewidth}{@{\extracolsep{\fill}}rrrrrrrrrrrr@{}}
\toprule
& & \multicolumn{5}{c}{$\ell_1$ ball} & \multicolumn{5}{c}{$\ell_2$ ball} \\
\cmidrule(lr){3-7}\cmidrule(l){8-12}
& & \multicolumn{3}{c}{Test} & \multicolumn{2}{c}{Full grid} &
\multicolumn{3}{c}{Test} & \multicolumn{2}{c}{Full grid} \\
\cmidrule(lr){3-5}\cmidrule(lr){6-7}\cmidrule(lr){8-10}\cmidrule(l){11-12}
$q$ & $d$ & Compact & Wide & Integer & Wide & Limit & Compact & Wide & Integer & Wide & Limit \\
\midrule
5 & 4 & 72.15 & 91.31 & 100.00 & 90.88 & 90.88 & 72.95 & 81.98 & 90.66 & 80.64 & 80.64 \\
5 & 5 & 71.77 & 86.99 & 100.00 & 87.14 & 87.14 & 70.38 & 81.52 & 94.88 & 81.70 & 81.70 \\
5 & 6 & 70.90 & 83.00 & 100.00 & 82.98 & 82.98 & 68.87 & 75.86 & 92.86 & 75.81 & 75.81 \\
5 & 7 & 69.44 & 78.89 & 100.00 & 78.84 & 78.96 & 68.95 & 74.64 & 95.75 & 74.69 & 74.80 \\
5 & 8 & 67.67 & 77.06 & 100.00 & 77.07 & 77.07 & 66.78 & 72.71 & 95.65 & 72.66 & 72.66 \\
\addlinespace[2.7pt]
11 & 3 & 78.16 & 95.62 & 100.00 & 95.72 & 95.72 & 76.28 & 84.08 & 88.47 & 85.09 & 85.20 \\
11 & 4 & 74.84 & 91.55 & 100.00 & 91.52 & 91.52 & 73.68 & 83.65 & 92.09 & 83.49 & 83.49 \\
11 & 5 & 72.05 & 87.07 & 100.00 & 87.15 & 87.30 & 70.81 & 78.76 & 91.69 & 78.86 & 79.01 \\
11 & 6 & 69.73 & 83.87 & 100.00 & 83.65 & 83.76 & 69.04 & 75.00 & 91.13 & 74.77 & 74.88 \\
\addlinespace[2.7pt]
17 & 3 & 79.06 & 95.62 & 100.00 & 95.66 & 95.75 & 77.69 & 86.92 & 91.30 & 87.11 & 87.20 \\
17 & 4 & 74.88 & 91.23 & 100.00 & 91.45 & 91.61 & 73.65 & 83.01 & 91.79 & 83.09 & 83.39 \\
17 & 5 & 71.92 & 87.31 & 100.00 & 87.36 & 87.56 & 71.04 & 79.28 & 91.87 & 79.38 & 79.58 \\
\addlinespace[2.7pt]
31 & 3 & 79.01 & 95.65 & 100.00 & 95.71 & 95.81 & 78.33 & 87.16 & 91.45 & 87.19 & 87.53 \\
31 & 4 & 74.86 & 91.49 & 100.00 & 91.51 & 91.65 & 73.45 & 83.34 & 91.85 & 83.45 & 83.62 \\
\addlinespace[2.7pt]
127 & 3 & 78.94 & 95.73 & 100.00 & 95.74 & 95.83 & 78.09 & 87.43 & 91.71 & 87.34 & 87.50 \\
\bottomrule
\end{tabular*}
\end{table}

\begin{table}[!htbp]
\centering
\caption{Eight-input controls at $q=5$, with 2,000 labels and the same 4,096 test inputs per map across procedures. Entries are means over 16 maps (\%). Balanced accuracy averages the two class recalls. The compact reference supplies the first two latent axes. Both other references supply all eight.}
\label{tab:ball-controls}
\small
\renewcommand{\arraystretch}{1.2}
\begin{tabular*}{\linewidth}{@{\extracolsep{\fill}}llrrrr@{}}
\toprule
& & \multicolumn{2}{c}{$\ell_1$ ball} & \multicolumn{2}{c}{$\ell_2$ ball}\\
\cmidrule(lr){3-4}\cmidrule(l){5-6}
Readout & Directions & Accuracy & Balanced & Accuracy & Balanced\\
\midrule
Compact network & Raw axes & 51.82 & 49.95 & 52.95 & 49.98 \\
& Shuffled labels & 51.73 & 49.88 & 52.53 & 49.94 \\
& Reference & 67.51 & 67.67 & 66.91 & 67.12 \\
& Learned & 67.67 & 67.83 & 66.78 & 67.01 \\
\midrule
Wider network & Shuffled labels & 51.56 & 50.18 & 52.21 & 50.16 \\
& Reference & 77.06 & 76.54 & 72.71 & 72.08 \\
& Learned & 77.06 & 76.54 & 72.71 & 72.08 \\
\midrule
Integer sum & Shuffled labels & 51.97 & 49.90 & 53.03 & 49.98 \\
& Reference & 100.00 & 100.00 & 95.65 & 95.68 \\
& Learned & 100.00 & 100.00 & 95.65 & 95.68 \\
\bottomrule
\end{tabular*}
\end{table}

\clearpage
\section{Additional comparisons and uncertainty}\label{app:extra}
\subsection{Which observations are paired?}
The two fixed matrices in Section~\ref{sec:knownresults} share the split and search-seed indices in Appendix~\ref{app:design}. For each of the 128 cells, we subtract the full-domain accuracy of Moves from that of Start. Resampling uses the same split and seed indices across both maps and all four fields. In contrast, the fresh experiment has 64 distinct blocks. Within each field, every block has its own draw of a map, a sample, and a search seed. The two designs estimate different averages.

\begin{table}[htbp]
\caption{Paired full-domain gains in percentage points. For a fixed map, Split and Seed are the sample standard deviations of the four marginal means over each factor. The pooled fixed row averages both maps before computing these marginal means. SD describes all cell differences in the row. The range gives the minimum and maximum.}\label{tab:variance}
\centering\small
\begin{tabular*}{\linewidth}{@{\extracolsep{\fill}}llrrrrrr@{}}
\toprule
Design & Field & Wins/pairs & Mean & SD & Split & Seed & Range\\
\midrule
$M_L$ &251&16/16&18.95&5.15&1.72&4.49&9.03--29.63\\
&257&16/16&22.62&7.34&2.24&6.55&7.07--31.12\\
&3329&16/16&22.89&5.53&1.28&4.92&10.92--31.12\\
&3331&16/16&23.58&4.89&2.49&1.28&15.22--34.73\\
&All&64/64&22.01&5.95&1.15&0.60&7.07--34.73\\
\midrule
$M_S$ &251&16/16&17.72&6.20&2.71&5.46&5.66--27.82\\
&257&16/16&20.25&7.77&2.51&6.06&5.67--31.29\\
&3329&16/16&21.49&6.30&1.88&5.26&9.31--31.04\\
&3331&16/16&22.61&5.31&1.84&2.42&13.89--34.77\\
&All&64/64&20.52&6.56&1.02&1.25&5.66--34.77\\
\midrule
Both fixed&All&128/128&21.26&6.28&0.98&0.88&5.66--34.77\\
\midrule
Fresh &251&16/16&22.74&7.52&--&--&11.45--38.64\\
&257&16/16&21.17&7.72&--&--&9.09--32.95\\
&3329&16/16&16.85&6.80&--&--&4.20--26.23\\
&3331&16/16&20.12&5.94&--&--&5.34--28.89\\
&All&64/64&20.22&7.20&--&--&4.20--38.64\\
\bottomrule
\end{tabular*}
\end{table}

The descriptive crossed intervals for $M_L$ and $M_S$ are $[20.57,23.22]$ and $[18.79,22.06]$. The differences by split, seed, and field appear in \texttt{fixed\_pairs.csv} and \texttt{fresh\_pairs.csv}. With only one seed per fresh map, the standard deviation across fresh blocks combines several sources of variation. There is no separate estimate of seed variance on a fixed fresh map.

\paragraph{Paired inference.}
The two-sided sign test in the main text uses the 64 fresh blocks only. Under the stronger null of independent sign symmetry conditional on the absolute paired differences, the paired permutation test using the absolute mean difference gives the same result. All differences are strictly positive. Only the two constant sign vectors out of $2^{64}$ attain the observed absolute mean, giving $p=2^{-63}\simeq1.08\times10^{-19}$. The assumptions concern repeated sampling of blocks. The interventions were deterministic given their random draws, with no random allocation of treatment labels. These exploratory tests use no adjustment for multiple contrasts.

\clearpage
\subsection{Dense update bases, random search and Adam}\label{app:controls}
All seven field-valued arms in Table~\ref{tab:bases} use the same training, validation, and test samples as Table~\ref{tab:fresh}. For block $i$ and prime $q$, PCG64 seeded by $[71429,q,i]$ generates the independent basis $Q_0$ by drawing each of four entries uniformly from the nonzero residues and rejecting singular matrices. We retain any coincidental alignment with $M$. The reset in \eqref{eq:moves} always uses the coordinates of the incumbent in its own update basis.

\begin{table}[htbp]
\caption{Supplied-map extension on the same 64 XOR blocks. Each row gives the initial first-layer weights, update basis, mean held-out accuracy and mean full-domain accuracy (\%), sample SD of full-domain accuracy in percentage points, and number of strict crossings. The last row redraws complete networks.}\label{tab:bases}
\centering\small
\begin{tabular*}{\linewidth}{@{\extracolsep{\fill}}lccrrrr@{}}
\toprule
Method & Initial & Basis & Test & Full & SD & Crossings\\
\midrule
Native & $S$ & $I$ & 49.95 & 50.12 & 0.39 & 0\\
Moves & $S$ & $M$ & 49.84 & 50.07 & 0.17 & 0\\
Neutral & $S$ & $Q_0$ & 49.83 & 50.07 & 0.16 & 0\\
Start & $SM$ & $I$ & 70.24 & 70.29 & 7.19 & 18\\
Both & $SM$ & $M$ & 71.34 & 71.23 & 6.58 & 18\\
Start + Neutral & $SM$ & $Q_0$ & 70.73 & 70.79 & 7.41 & 20\\
\midrule
Random search & $S$ & -- & 50.38 & 50.03 & 0.16 & 0\\
\bottomrule
\end{tabular*}
\end{table}

\paragraph{Objective budget.}
Random search starts from Native, then uses PCG64 seeded by $[71430,q,i]$ for 30,000 independent networks with sign weights and uniform field biases. It retains the earliest maximiser of the training objective, checking the incumbent on validation initially and after every 30 candidates. It selects the earliest validation maximiser. This matches the local rule's 30,001 training evaluations and 1,001 validation checks. Local search can reach weights beyond the support of the initial distribution. Start exceeded random search by 20.26 points $[18.56,21.94]$ on the full grid. At the aligned start, changing the basis from $I$ to $Q_0$ gave a much smaller difference of 0.49 points $[-0.41,1.44]$.

\paragraph{Real-valued comparison.}
We centred either $x$ or $z$ and divided each coordinate by $H$. A real-valued network of widths $(5,5,3)$ used ReLU hidden layers and a scalar logit with a zero cut. Initial biases were zero. Hidden and output weights were independent centred Gaussian draws with variances $2/k$ and $1/k$, respectively, for fan-in $k$. The two fits shared initial parameters and epoch permutations from PCG64 seeds $[71432,q,i]$ and $[71433,q,i]$. Adam minimised mean binary cross-entropy over 200 epochs, each with 16 batches of 125, using learning rate $0.01$, moment coefficients $(0.9,0.999)$, bias correction, $\epsilon=10^{-8}$, and no regularisation. Among epoch zero and all endpoints, we maximised validation accuracy, then minimised validation loss, then preferred the earlier model. The observed and latent test accuracies had SDs of 2.35 and 10.08 points. Individual paired gains ranged from 2.20 to 49.70 points.

\paragraph{Checks and uncertainty.}
The 448 field fits include 192 replays of Native, Moves, and Start. We checked these repeats against the states and confusion counts of the corresponding fits in Section~\ref{sec:knownresults}. A second scoring routine checked the selected field models. The 128 real-valued fits used the same blocks. The pointwise intervals here use 10,000 paired resamples within field, with PCG64 seeds 71431 for field contrasts and 71435 for Adam. Tables~\ref{tab:contrasts} and~\ref{tab:byfield} use separate resamples.

\clearpage
\subsection{Uncertainty across training budgets}
\begin{table}[htbp]
\caption{XOR on 128 two-dimensional maps. The accuracy columns describe held-out performance. The \emph{Exact} column counts zero-error classifiers on the full grid. Intervals are pointwise 95\% map bootstrap percentiles, resampling whole trajectories within each field. Values are percentages except for $n$, the exact count, and the between-map SD in percentage points. At $n=768$ a third decimal distinguishes the upper endpoint from 100\%.}\label{tab:curve}
\centering\small
\begin{tabular*}{\linewidth}{@{\extracolsep{\fill}}rrrrrrr@{}}
\toprule
$n$ & Test & SD & Test interval & Exact & Exact (\%) & Exact interval\\
\midrule
16 & 50.94 & 4.43 & $[50.24,51.75]$ & 0 & 0.00 & $[0.00,0.00]$\\
32 & 56.96 & 8.96 & $[55.48,58.51]$ & 0 & 0.00 & $[0.00,0.00]$\\
64 & 83.15 & 16.81 & $[80.45,85.75]$ & 32 & 25.00 & $[17.97,32.03]$\\
96 & 97.10 & 8.29 & $[95.66,98.36]$ & 67 & 52.34 & $[44.53,60.16]$\\
128 & 99.41 & 2.27 & $[98.97,99.68]$ & 79 & 61.72 & $[54.69,68.75]$\\
192 & 99.75 & 0.44 & $[99.67,99.82]$ & 89 & 69.53 & $[62.50,76.56]$\\
256 & 99.87 & 0.29 & $[99.82,99.92]$ & 103 & 80.47 & $[74.22,85.94]$\\
384 & 99.95 & 0.18 & $[99.92,99.97]$ & 116 & 90.63 & $[85.94,95.31]$\\
512 & 99.98 & 0.13 & $[99.95,99.99]$ & 122 & 95.31 & $[91.41,98.44]$\\
768 & 99.989 & 0.07 & $[99.976,99.999]$ & 124 & 96.88 & $[93.75,99.22]$\\
1,024 & 100.00 & 0.00 & $[100.00,100.00]$ & 128 & 100.00 & $[100.00,100.00]$\\
1,500 & 100.00 & 0.00 & $[100.00,100.00]$ & 128 & 100.00 & $[100.00,100.00]$\\
2,000 & 100.00 & 0.00 & $[100.00,100.00]$ & 128 & 100.00 & $[100.00,100.00]$\\
\bottomrule
\end{tabular*}
\end{table}

At the ends of the curve, the empirical bootstrap cannot show uncertainty about unseen draws. A conservative simultaneous lower bound for the mean success probability is available when every map succeeds. For independent map draws with success probabilities $p_i$ at a fixed budget, the probability of observing all successes is $\prod_i p_i\le\bar p^{128}$ by the arithmetic--geometric mean inequality. Report $(0.05/13)^{1/128}\simeq0.9575$ if all 128 succeed, and zero otherwise. The probability of overstating the mean at any of the 13 budgets is at most 0.05 by a union bound, regardless of dependence between budgets. This empirical statement for XOR differs from the per-map guarantee for either task in Corollary~\ref{cor:joint}.

\subsection{Computational cost}
\begin{table}[htbp]
\caption{Streaming direction search per map, including the permuted-label control. Wall time is the median across the first five blocks of each setting. Peak is the largest process high-water mark. The implementation shares projections across tasks and training prefixes.}\label{tab:profile}
\centering\small
\begin{tabular*}{\linewidth}{@{\extracolsep{\fill}}rrrrrrrr@{}}
\toprule
$q$ & $d$ & Pairs & Max.\ $n$ & Prefixes & Tasks & Wall (s) & Peak (MiB)\\
\midrule
5 & 4 & 312 & 384 & 8 & 6 & 0.0011 & 77.73\\
5 & 5 & 1,562 & 2,000 & 13 & 6 & 0.0103 & 77.68\\
5 & 6 & 7,812 & 2,000 & 13 & 6 & 0.0531 & 77.93\\
5 & 7 & 39,062 & 2,000 & 13 & 6 & 0.2881 & 77.92\\
5 & 8 & 195,312 & 2,000 & 13 & 6 & 1.5124 & 77.98\\
127 & 2 & 8,064 & 2,000 & 13 & 4 & 0.0294 & 77.83\\
127 & 3 & 1,024,191 & 2,000 & 13 & 6 & 5.0882 & 77.84\\
509 & 2 & 129,540 & 2,000 & 13 & 4 & 0.4742 & 77.74\\
\bottomrule
\end{tabular*}
\end{table}

We timed the search after input loading and compilation, ending when the ranked sets had been selected. This excludes readout fitting and full-grid scoring. The Linux process high-water mark (\texttt{VmHWM}) includes the interpreter, libraries, and inputs. Across settings, the median resident memory before search ranged from 76.00 to 76.31\,MiB. All 40 searches selected the same directions as the corresponding fits in the dimension study.

\begin{thebibliography}{60}
\providecommand{\natexlab}[1]{#1}
\providecommand{\url}[1]{\texttt{#1}}
\expandafter\ifx\csname urlstyle\endcsname\relax
\providecommand{\doi}[1]{doi: #1}\else
\providecommand{\doi}{doi: \begingroup \urlstyle{rm}\Url}\fi
\bibitem[Abbe and Boix-Adsera(2022)]{abbe2022}
Emmanuel Abbe and Enric Boix-Adsera.
\newblock On the non-universality of deep learning: Quantifying the cost of symmetry.
\newblock In \emph{Advances in Neural Information Processing Systems}, volume~35, pages 17188--17201, 2022.
\newblock \doi{10.52202/068431-1250}.
\bibitem[Alon(2013)]{alon2013carries}
Noga Alon.
\newblock Minimizing the number of carries in addition.
\newblock \emph{SIAM Journal on Discrete Mathematics}, 27\penalty0 (1):\penalty0 562--566, 2013.
\newblock \doi{10.1137/120890612}.
\bibitem[Amari(1998)]{amari1998}
S.~Amari.
\newblock Natural gradient works efficiently in learning.
\newblock \emph{Neural Computation}, 10\penalty0 (2):\penalty0 251--276, 1998.
\newblock \doi{10.1162/089976698300017746}.
\bibitem[Angelakis(2025)]{angelakis2025tests}
A.~Angelakis.
\newblock A shallow-deep neural network approach combining noninvasive tests to enhance advanced fibrosis detection in metabolic dysfunction--associated steatotic liver disease patients.
\newblock \emph{Journal of Hepatology}, 82:\penalty0 S533, 2025.
\newblock \doi{10.1016/S0168-8278(25)01463-1}.
\newblock \href{https://www.postersessiononline.eu/173580348_eu/congresos/EASL2025/aula/-WED_369_EASL2025.pdf}{{EASL} poster {WED-369}}.
\bibitem[Angelakis et~al.(2018{\natexlab{a}})Angelakis, Gatos, Loupas, Vafiadis, Manesis, and Zoumpoulis]{angelakis2018acr}
A.~Angelakis, I.~Gatos, T.~Loupas, I.~Vafiadis, E.~Manesis, and P.~Zoumpoulis.
\newblock A deep learning approach to the non-alcoholic fatty liver disease binary classification problem using patient's gender and features derived from {B}-mode ultrasound images regarding speed of sound and echogenicity.
\newblock American College of Radiology ({ACR}) Annual Meeting, ePoster, 2018{\natexlab{a}}.
\bibitem[Angelakis et~al.(2018{\natexlab{b}})Angelakis, Gatos, Soultatos, et~al.]{angelakis2018ecr}
A.~Angelakis, I.~Gatos, A.~Soultatos, et~al.
\newblock A deep-learning approach to the significant liver fibrosis binary classification problem using gender, morphologic and hemodynamic measurements derived from {B}-mode ultrasound images.
\newblock \emph{Insights into Imaging}, 9\penalty0 (Suppl. 1):\penalty0 S279, 2018{\natexlab{b}}.
\newblock \href{https://doi.org/10.1007/s13244-018-0603-8}{{ECR} abstract {B-0430}}.
\bibitem[Angelakis et~al.(2018{\natexlab{c}})Angelakis, Gatos, Theotokas, Panteleakou, Kanavaki, Soultatos, Vafiadis, Manesis, and Zoumpoulis]{angelakis2018icim}
A.~Angelakis, I.~Gatos, I.~Theotokas, E.~Panteleakou, A.~Kanavaki, A.~Soultatos, I.~Vafiadis, E.~Manesis, and P.~Zoumpoulis.
\newblock A deep learning approach to the significant liver fibrosis binary classification problem using patient's gender and shear wave elastographic measurement.
\newblock In \emph{10th International Congress of Internal Medicine, e-Abstract Book}, page~33, Athens, 2018{\natexlab{c}}.
\newblock \href{https://www.conferre.gr/events/pdf/e-abstract\%20book\%2010\%20International\%20Congress\%20of\%20Internal\%20Medicine.pdf\#page=33}{{OP25}}. See also \href{https://www.conferre.gr/events/pdf/e-abstract\%20book\%2010\%20International\%20Congress\%20of\%20Internal\%20Medicine.pdf\#page=60}{{ePP03}, p.~60} on {B}-mode morphology and haemodynamics in 199 patients.
\bibitem[Angelakis et~al.(2018{\natexlab{d}})Angelakis, Gatos, Theotokas, Panteleakou, Kanavaki, Soultatos, Vafiadis, Manesis, and Zoumpoulis]{angelakis2018aium}
A.~Angelakis, I.~Gatos, I.~Theotokas, E.~Panteleakou, A.~Kanavaki, A.~Soultatos, I.~Vafiadis, E.~K. Manesis, and P.~S. Zoumpoulis.
\newblock Binary classification of chronic liver disease patients using deep learning on morphologic {B}-mode and demographic data.
\newblock \emph{Journal of Ultrasound in Medicine}, 37\penalty0 (S1):\penalty0 S3, 2018{\natexlab{d}}.
\newblock {AIUM} convention abstract, \href{https://doi.org/10.1002/jum.14750}{2018 Scientific Program}.
\bibitem[Angelakis et~al.(2026)Angelakis, De~Vito, Trifylli, and Ferrucci]{angelakis2026sdnn}
Athanasios Angelakis, Gabriele De~Vito, Eleni-Myrto Trifylli, and Filomena Ferrucci.
\newblock Machine-learning-enhanced non-invasive testing for {MASLD} fibrosis: Shallow-deep neural networks versus {FIB-4}, tabular foundation models, and large language models, 2026.
\newblock \href{https://arxiv.org/abs/2605.20523}{{arXiv}:2605.20523}. Related congress abstract by G.~De Vito, E.-M.~Trifylli, F.~Ferrucci and A.~Angelakis, \href{https://doi.org/10.1016/S0168-8278(26)01615-6}{{EASL} {WED-055-YI}, \emph{Journal of Hepatology} 84:S567--S568} (2026).
\bibitem[Barak et~al.(2022)Barak, Edelman, Goel, et~al.]{barak2022}
B.~Barak, B.~Edelman, S.~Goel, et~al.
\newblock Hidden progress in deep learning: {SGD} learns parities near the computational limit.
\newblock In \emph{Advances in Neural Information Processing Systems}, volume~35, pages 21750--21764, 2022.
\newblock \doi{10.52202/068431-1581}.
\bibitem[Bardenet and Maillard(2015)]{bardenet2015}
R.~Bardenet and O.-A. Maillard.
\newblock Concentration inequalities for sampling without replacement.
\newblock \emph{Bernoulli}, 21\penalty0 (3):\penalty0 1361--1385, 2015.
\newblock \doi{10.3150/14-BEJ605}.
\bibitem[Battiti and Tecchiolli(1995)]{battiti1995tabu}
Roberto Battiti and Giampietro Tecchiolli.
\newblock Training neural nets with the reactive tabu search.
\newblock \emph{IEEE Transactions on Neural Networks}, 6\penalty0 (5):\penalty0 1185--1200, 1995.
\newblock \doi{10.1109/72.410361}.
\bibitem[Bietti et~al.(2025)Bietti, Bruna, and Pillaud-Vivien]{bietti2025}
A.~Bietti, J.~Bruna, and L.~Pillaud-Vivien.
\newblock On learning {Gaussian} multi-index models with gradient flow part {I}: General properties and two-timescale learning.
\newblock \emph{Communications on Pure and Applied Mathematics}, 78\penalty0 (12):\penalty0 2354--2435, 2025.
\newblock \doi{10.1002/cpa.70006}.
\bibitem[Blackwell(1953)]{blackwell1953}
D.~Blackwell.
\newblock Equivalent comparisons of experiments.
\newblock \emph{The Annals of Mathematical Statistics}, 24\penalty0 (2):\penalty0 265--272, 1953.
\newblock \doi{10.1214/aoms/1177729032}.
\bibitem[Blumer et~al.(1987)Blumer, Ehrenfeucht, Haussler, and Warmuth]{blumer1987}
A.~Blumer, A.~Ehrenfeucht, D.~Haussler, and M.~K. Warmuth.
\newblock {Occam}'s razor.
\newblock \emph{Information Processing Letters}, 24\penalty0 (6):\penalty0 377--380, 1987.
\newblock \doi{10.1016/0020-0190(87)90114-1}.
\bibitem[Chughtai et~al.(2023)Chughtai, Chan, and Nanda]{chughtai2023}
B.~Chughtai, L.~Chan, and N.~Nanda.
\newblock A toy model of universality: Reverse engineering how networks learn group operations.
\newblock In \emph{Proceedings of the 40th International Conference on Machine Learning}, volume 202 of \emph{Proceedings of Machine Learning Research}, pages 6243--6267, 2023.
\newblock URL \url{https://proceedings.mlr.press/v202/chughtai23a.html}.
\bibitem[Cook and Weisberg(1991)]{cook1991}
R.~D. Cook and S.~Weisberg.
\newblock Comment.
\newblock \emph{Journal of the American Statistical Association}, 86\penalty0 (414):\penalty0 328--332, 1991.
\newblock \doi{10.1080/01621459.1991.10475036}.
\newblock Discussion of K.-C.~Li's paper on sliced inverse regression for dimension reduction.
\bibitem[Damian et~al.(2022)Damian, Lee, and Soltanolkotabi]{damian2022}
A.~Damian, J.~Lee, and M.~Soltanolkotabi.
\newblock Neural networks can learn representations with gradient descent.
\newblock In \emph{Proceedings of the 35th Conference on Learning Theory}, volume 178 of \emph{Proceedings of Machine Learning Research}, pages 5413--5452, 2022.
\newblock URL \url{https://proceedings.mlr.press/v178/damian22a.html}.
\bibitem[Daniely and Malach(2020)]{daniely2020}
A.~Daniely and E.~Malach.
\newblock Learning parities with neural networks.
\newblock In \emph{Advances in Neural Information Processing Systems}, volume~33, pages 20356--20365, 2020.
\bibitem[Devroye et~al.(1996)Devroye, Gy{\"o}rfi, and Lugosi]{devroye1996}
L.~Devroye, L.~Gy{\"o}rfi, and G.~Lugosi.
\newblock \emph{A Probabilistic Theory of Pattern Recognition}.
\newblock Springer, New York, 1996.
\newblock \doi{10.1007/978-1-4612-0711-5}.
\bibitem[Duchi et~al.(2011)Duchi, Hazan, and Singer]{duchi2011}
J.~Duchi, E.~Hazan, and Y.~Singer.
\newblock Adaptive subgradient methods for online learning and stochastic optimization.
\newblock \emph{Journal of Machine Learning Research}, 12:\penalty0 2121--2159, 2011.
\newblock URL \url{https://jmlr.org/papers/v12/duchi11a.html}.
\bibitem[Edmonds(1971)]{edmonds1971}
J.~Edmonds.
\newblock Matroids and the greedy algorithm.
\newblock \emph{Mathematical Programming}, 1\penalty0 (1):\penalty0 127--136, 1971.
\newblock \doi{10.1007/BF01584082}.
\bibitem[Eldan and Shamir(2016)]{eldan2016}
R.~Eldan and O.~Shamir.
\newblock The power of depth for feedforward neural networks.
\newblock In \emph{29th Annual Conference on Learning Theory}, volume~49 of \emph{Proceedings of Machine Learning Research}, pages 907--940, 2016.
\newblock URL \url{https://proceedings.mlr.press/v49/eldan16.html}.
\bibitem[Fan and Lv(2008)]{fan2008}
Jianqing Fan and Jinchi Lv.
\newblock Sure independence screening for ultrahigh dimensional feature space.
\newblock \emph{Journal of the Royal Statistical Society, Series B}, 70\penalty0 (5):\penalty0 849--911, 2008.
\newblock \doi{10.1111/j.1467-9868.2008.00674.x}.
\bibitem[Friedman and Stuetzle(1981)]{friedman1981}
Jerome~H. Friedman and Werner Stuetzle.
\newblock Projection pursuit regression.
\newblock \emph{Journal of the American Statistical Association}, 76\penalty0 (376):\penalty0 817--823, 1981.
\newblock \doi{10.1080/01621459.1981.10477729}.
\bibitem[Gorishniy et~al.(2021)Gorishniy, Rubachev, Khrulkov, and Babenko]{gorishniy2021}
Y.~Gorishniy, I.~Rubachev, V.~Khrulkov, and A.~Babenko.
\newblock Revisiting deep learning models for tabular data.
\newblock In \emph{Advances in Neural Information Processing Systems}, volume~34, pages 18932--18943, 2021.
\bibitem[Gorishniy et~al.(2024)Gorishniy, Shlenskii, Rubachev, et~al.]{tabr2024}
Y.~Gorishniy, D.~Shlenskii, I.~Rubachev, et~al.
\newblock {TabR}: Tabular deep learning meets nearest neighbors.
\newblock In \emph{International Conference on Learning Representations}, 2024.
\bibitem[Grinsztajn et~al.(2022)Grinsztajn, Oyallon, and Varoquaux]{grinsztajn2022}
L.~Grinsztajn, E.~Oyallon, and G.~Varoquaux.
\newblock Why do tree-based models still outperform deep learning on typical tabular data?
\newblock In \emph{Advances in Neural Information Processing Systems}, volume~35, pages 507--520, 2022.
\newblock \doi{10.52202/068431-0037}.
\bibitem[Gromov(2023)]{gromov2023}
A.~Gromov.
\newblock Grokking modular arithmetic, 2023.
\newblock \href{https://arxiv.org/abs/2301.02679}{{arXiv}:2301.02679}.
\bibitem[Guyon and Elisseeff(2003)]{guyon2003}
I.~Guyon and A.~Elisseeff.
\newblock An introduction to variable and feature selection.
\newblock \emph{Journal of Machine Learning Research}, 3:\penalty0 1157--1182, 2003.
\newblock URL \url{https://jmlr.org/papers/v3/guyon03a.html}.
\bibitem[Hoeffding(1963)]{hoeffding1963}
Wassily Hoeffding.
\newblock Probability inequalities for sums of bounded random variables.
\newblock \emph{Journal of the American Statistical Association}, 58\penalty0 (301):\penalty0 13--30, 1963.
\newblock \doi{10.1080/01621459.1963.10500830}.
\bibitem[Hollmann et~al.(2025)Hollmann, M{\"u}ller, Purucker, et~al.]{hollmann2025}
N.~Hollmann, S.~M{\"u}ller, L.~Purucker, et~al.
\newblock Accurate predictions on small data with a tabular foundation model.
\newblock \emph{Nature}, 637\penalty0 (8045):\penalty0 319--326, 2025.
\newblock \doi{10.1038/s41586-024-08328-6}.
\bibitem[Holzm{\"u}ller et~al.(2024)Holzm{\"u}ller, Grinsztajn, and Steinwart]{realmlp2024}
D.~Holzm{\"u}ller, L.~Grinsztajn, and I.~Steinwart.
\newblock Better by default: Strong pre-tuned {MLP}s and boosted trees on tabular data.
\newblock In \emph{Advances in Neural Information Processing Systems}, volume~37, pages 26577--26658, 2024.
\newblock \doi{10.52202/079017-0837}.
\bibitem[Huber(1985)]{huber1985}
P.~J. Huber.
\newblock Projection pursuit.
\newblock \emph{The Annals of Statistics}, 13\penalty0 (2):\penalty0 435--475, 1985.
\newblock \doi{10.1214/aos/1176349519}.
\bibitem[Kingma and Ba(2015)]{kingma2015}
D.~P. Kingma and J.~Ba.
\newblock {Adam}: A method for stochastic optimization.
\newblock In \emph{International Conference on Learning Representations}, 2015.
\newblock URL \url{https://arxiv.org/abs/1412.6980}.
\bibitem[Lev(2001)]{lev2001sums}
Vsevolod~F. Lev.
\newblock Linear equations over {$\mathbb{F}_p$} and moments of exponential sums.
\newblock \emph{Duke Mathematical Journal}, 107\penalty0 (2):\penalty0 239--263, 2001.
\newblock \doi{10.1215/S0012-7094-01-10722-9}.
\bibitem[Li(1991)]{li1991}
K.-C. Li.
\newblock Sliced inverse regression for dimension reduction.
\newblock \emph{Journal of the American Statistical Association}, 86\penalty0 (414):\penalty0 316--327, 1991.
\newblock \doi{10.1080/01621459.1991.10475035}.
\bibitem[Ling et~al.(2022)Ling, Sharp, and Jacobson]{ling2022vectoradam}
Selena~Zihan Ling, Nicholas Sharp, and Alec Jacobson.
\newblock {VectorAdam} for rotation equivariant geometry optimization.
\newblock In \emph{Advances in Neural Information Processing Systems}, volume~35, pages 4111--4122, 2022.
\newblock \doi{10.52202/068431-0297}.
\bibitem[Liu et~al.(2022)Liu, Kitouni, Nolte, et~al.]{liu2022}
Z.~Liu, O.~Kitouni, N.~S. Nolte, et~al.
\newblock Towards understanding grokking: An effective theory of representation learning.
\newblock In \emph{Advances in Neural Information Processing Systems}, volume~35, pages 34651--34663, 2022.
\newblock \doi{10.52202/068431-2511}.
\bibitem[Martens(2020)]{martens2020}
J.~Martens.
\newblock New insights and perspectives on the natural gradient method.
\newblock \emph{Journal of Machine Learning Research}, 21\penalty0 (146):\penalty0 1--76, 2020.
\newblock URL \url{https://jmlr.org/papers/v21/17-678.html}.
\bibitem[McElfresh et~al.(2023)McElfresh, Khandagale, Valverde, et~al.]{mcelfresh2023}
D.~McElfresh, S.~Khandagale, J.~Valverde, et~al.
\newblock When do neural nets outperform boosted trees on tabular data?
\newblock In \emph{Advances in Neural Information Processing Systems}, volume~36, pages 76336--76369, 2023.
\newblock \doi{10.52202/075280-3337}.
\bibitem[Nanda et~al.(2023)Nanda, Chan, Lieberum, Smith, and Steinhardt]{nanda2023grokking}
Neel Nanda, Lawrence Chan, Tom Lieberum, Jess Smith, and Jacob Steinhardt.
\newblock Progress measures for grokking via mechanistic interpretability.
\newblock In \emph{International Conference on Learning Representations}, 2023.
\bibitem[Ng(2004)]{ng2004}
A.~Y. Ng.
\newblock Feature selection, {$L_1$} vs.\ {$L_2$} regularization, and rotational invariance.
\newblock In \emph{Proceedings of the 21st International Conference on Machine Learning}, 2004.
\newblock \doi{10.1145/1015330.1015435}.
\bibitem[Owen(2007)]{owen2007pigeonhole}
Art~B. Owen.
\newblock The pigeonhole bootstrap.
\newblock \emph{The Annals of Applied Statistics}, 1\penalty0 (2):\penalty0 386--411, 2007.
\newblock \doi{10.1214/07-AOAS122}.
\bibitem[Pollard(1974)]{pollard1974}
J.~M. Pollard.
\newblock A generalisation of the theorem of {Cauchy} and {Davenport}.
\newblock \emph{Journal of the London Mathematical Society}, s2-8\penalty0 (3):\penalty0 460--462, 1974.
\newblock \doi{10.1112/jlms/s2-8.3.460}.
\bibitem[Power et~al.(2022)Power, Burda, Edwards, Babuschkin, and Misra]{power2022}
A.~Power, Y.~Burda, H.~Edwards, I.~Babuschkin, and V.~Misra.
\newblock Grokking: Generalization beyond overfitting on small algorithmic datasets, 2022.
\newblock \href{https://arxiv.org/abs/2201.02177}{{arXiv}:2201.02177}.
\bibitem[Safran and Lee(2022)]{safran2022}
I.~Safran and J.~Lee.
\newblock Optimization-based separations for neural networks.
\newblock In \emph{35th Annual Conference on Learning Theory}, volume 178 of \emph{Proceedings of Machine Learning Research}, pages 3--64, 2022.
\newblock URL \url{https://proceedings.mlr.press/v178/safran22a.html}.
\bibitem[Safran and Shamir(2017)]{safran2017}
I.~Safran and O.~Shamir.
\newblock Depth-width tradeoffs in approximating natural functions with neural networks.
\newblock In \emph{Proceedings of the 34th International Conference on Machine Learning}, volume~70 of \emph{Proceedings of Machine Learning Research}, pages 2979--2987, 2017.
\newblock URL \url{https://proceedings.mlr.press/v70/safran17a.html}.
\bibitem[Serfling(1974)]{serfling1974}
R.~J. Serfling.
\newblock Probability inequalities for the sum in sampling without replacement.
\newblock \emph{The Annals of Statistics}, 2\penalty0 (1):\penalty0 39--48, 1974.
\newblock \doi{10.1214/aos/1176342611}.
\bibitem[Shang et~al.(2016)Shang, Sohn, Almeida, and Lee]{shang2016}
W.~Shang, K.~Sohn, D.~Almeida, and H.~Lee.
\newblock Understanding and improving convolutional neural networks via concatenated rectified linear units.
\newblock In \emph{Proceedings of the 33rd International Conference on Machine Learning}, volume~48 of \emph{Proceedings of Machine Learning Research}, pages 2217--2225, 2016.
\newblock URL \url{https://proceedings.mlr.press/v48/shang16.html}.
\bibitem[Sterling et~al.(2006)Sterling, Lissen, Clumeck, et~al.]{sterling2006}
R.~K. Sterling, E.~Lissen, N.~Clumeck, et~al.
\newblock Development of a simple noninvasive index to predict significant fibrosis in patients with {HIV/HCV} coinfection.
\newblock \emph{Hepatology}, 43\penalty0 (6):\penalty0 1317--1325, 2006.
\newblock \doi{10.1002/hep.21178}.
\bibitem[Trifylli et~al.(2025{\natexlab{a}})Trifylli, Angelakis, Kriebardis, Papadopoulos, Fortis, Pantazatou, Koskinas, Kranidioti, Koustas, Sarantis, Manolakopoulos, and Deutsch]{trifylli2025vesicles}
E.-M. Trifylli, A.~Angelakis, A.~Kriebardis, N.~Papadopoulos, S.~Fortis, V.~Pantazatou, I.~Koskinas, H.~Kranidioti, E.~Koustas, P.~Sarantis, S.~Manolakopoulos, and M.~Deutsch.
\newblock Shallow-deep neural networks reveal extracellular vesicles as robust biomarkers for liver steatosis stages {S0} vs.\ {S1--S3} in metabolic dysfunction-associated steatotic liver disease patients.
\newblock \emph{Journal of Hepatology}, 82:\penalty0 S617, 2025{\natexlab{a}}.
\newblock \doi{10.1016/S0168-8278(25)01657-5}.
\newblock \href{https://www.postersessiononline.eu/173580348_eu/congresos/EASL2025/aula/-FRI_439_EASL2025.pdf}{{EASL} poster {FRI-439}}.
\bibitem[Trifylli et~al.(2025{\natexlab{b}})Trifylli, Angelakis, Kriebardis, et~al.]{trifylli2025hsbmb}
E.~M. Trifylli, A.~Angelakis, A.~G. Kriebardis, et~al.
\newblock Prediction of hepatic steatosis in {MASLD} patients using extracellular vesicles: Shallow deep neural networks outperform a foundation model.
\newblock In \emph{Hellenic Society for Biochemistry and Molecular Biology, Congress Abstract Book}, page~57, Athens, 2025{\natexlab{b}}.
\newblock \href{https://eebmbcongress.gr/wp-content/uploads/2025/12/ABSTRACT-BOOK.pdf\#page=58}{Conference abstract}.
\bibitem[Trifylli et~al.(2025{\natexlab{c}})Trifylli, Leszczynska, Kriebardis, Papadopoulos, Deutsch, and Angelakis]{trifylli2025proteins}
E.-M. Trifylli, A.~Leszczynska, A.~Kriebardis, N.~Papadopoulos, M.~Deutsch, and A.~Angelakis.
\newblock Three proteins in advanced liver fibrosis: A minimalistic shallowdeep neural network approach on metabolic dysfunction--associated steatotic liver disease patients using open data.
\newblock \emph{Journal of Hepatology}, 82:\penalty0 S533, 2025{\natexlab{c}}.
\newblock \doi{10.1016/S0168-8278(25)01462-X}.
\newblock \href{https://www.postersessiononline.eu/173580348_eu/congresos/EASL2025/aula/-WED_368_EASL2025.pdf}{{EASL} poster {WED-368}}. Related presentation by A.~Angelakis, \href{https://eebmbcongress.gr/wp-content/uploads/2025/11/Program-Young-Scientists-Forum_FINAL.pdf\#page=6}{{HSBMB} Young Scientists Forum, talk~18} (2025).
\bibitem[Wilson and Zanasi(2021)]{wilson2021boolean}
Paul Wilson and Fabio Zanasi.
\newblock Reverse derivative ascent: A categorical approach to learning {Boolean} circuits.
\newblock In \emph{Proceedings of the 3rd Annual International Applied Category Theory Conference 2020}, volume 333 of \emph{Electronic Proceedings in Theoretical Computer Science}, pages 247--260, 2021.
\newblock \doi{10.4204/EPTCS.333.17}.
\bibitem[Xia et~al.(2002)Xia, Tong, Li, and Zhu]{xia2002}
Y.~Xia, H.~Tong, W.~K. Li, and L.-X. Zhu.
\newblock An adaptive estimation of dimension reduction space.
\newblock \emph{Journal of the Royal Statistical Society, Series B}, 64\penalty0 (3):\penalty0 363--410, 2002.
\newblock \doi{10.1111/1467-9868.03411}.
\bibitem[Zhang et~al.(2025)Zhang, Maes, Milligan, Jolicoeur-Martineau, Mitliagkas, Scieur, Lacoste-Julien, and Guille-Escuret]{zhang2025adam}
Tianyue Zhang, Lucas Maes, Alan Milligan, Alexia Jolicoeur-Martineau, Ioannis Mitliagkas, Damien Scieur, Simon Lacoste-Julien, and Charles Guille-Escuret.
\newblock Understanding {Adam} requires better rotation dependent assumptions.
\newblock In \emph{Advances in Neural Information Processing Systems}, volume~38, pages 127604--127645, 2025.
\newblock \doi{10.52202/085713-3838}.
\bibitem[Zhang and Zhang(2026)]{zhang2026bases}
Zheng Zhang and Na~Zhang.
\newblock From symmetry to invariance: Learning {Galois} equivalent representations in finite fields, 2026.
\newblock \href{https://arxiv.org/abs/2608.22513}{{arXiv}:2608.22513}.
\bibitem[Zhong et~al.(2023)Zhong, Liu, Tegmark, and Andreas]{zhong2023}
Z.~Zhong, Z.~Liu, M.~Tegmark, and J.~Andreas.
\newblock The clock and the pizza: Two stories in mechanistic explanation of neural networks.
\newblock In \emph{Advances in Neural Information Processing Systems}, volume~36, pages 27223--27250, 2023.
\newblock \doi{10.52202/075280-1186}.
\bibitem[Zubkov et~al.(2026)Zubkov, Wu, Yang, Mody, and Chen]{zubkov2026finite}
Maksym Zubkov, Carol Wu, Shiwei Yang, Param Mody, and Yifei Chen.
\newblock Expressivity of shallow neural networks over finite fields, 2026.
\newblock \href{https://arxiv.org/abs/2607.17090}{{arXiv}:2607.17090}.
\end{thebibliography}
\end{document}